\documentclass[letterpaper]{article}
\usepackage{aaai2027} 
\usepackage[hyphens]{url}
\usepackage{graphicx}
\usepackage{natbib}
\usepackage{caption}
\usepackage{booktabs}
\usepackage{amsmath}
\usepackage{tabularx}
\usepackage{array}
\usepackage{placeins}

\DeclareUrlCommand\codepath{\urlstyle{same}\sffamily}

\title{RAIL: Rational- and Human-Anchored Inspection of Cognitive Bias \\
in LLM Multi-Agent Systems}

\author{
    Yiran Zhao\textsuperscript{\rm 1},
    Lu Zhou\textsuperscript{\rm 1,\rm 6}\corresponding,
    Ruyi Chen\textsuperscript{\rm 1},
    Yufei Chen\textsuperscript{\rm 2},\\
    Xiaogang Xu\textsuperscript{\rm 3,\rm 4,\rm 5}\thanks{Project leader.},
    Jiafei Wu\textsuperscript{\rm 3,\rm 4,\rm 5},
    Liming Fang\textsuperscript{\rm 1},
    Zhe Liu\textsuperscript{\rm 3,\rm 4,\rm 5}\corresponding
}
\affiliations{
    \textsuperscript{\rm 1}Nanjing University of Aeronautics and Astronautics,\\
    \textsuperscript{\rm 2}Shandong University,\\
    \textsuperscript{\rm 3}Ningbo Global Innovation Center, Zhejiang University,\\
    \textsuperscript{\rm 4}School of Software Technology, Zhejiang University,\\
    \textsuperscript{\rm 5}Innovation and Management Center, School of Software Technology (Ningbo), Zhejiang University,\\
    \textsuperscript{\rm 6}Collaborative Innovation Center of Novel Software Technology and Industrialization\\
    \{yrzhao, lu.zhou\}@nuaa.edu.cn, zhe.liu@zju.edu.cn
}

\begin{document}

\maketitle

\begin{abstract}
LLM-based multi-agent systems (MAS) are increasingly used in open-ended decision-making and simulation tasks, yet final outputs alone do not reveal whether their judgment, updating, negotiation, and action processes are reliable and aligned with application goals. Cognitive bias offers a measurable diagnostic lens for this gap. We introduce \textbf{RAIL} (\textbf{R}ational- and Human-\textbf{A}nchored \textbf{I}nspection for \textbf{L}LM-based multi-agent systems), a framework for diagnosing cognitive bias in MAS. RAIL uses controlled cognitive-bias probes with rational anchors and empirical human references to construct configuration-aware cognitive profiles, performs representation/inference/action (R/I/A) process attribution, tracks interaction trajectories, and translates selected signals into diagnosis-aligned guidance for external validation. Controlled diagnosis shows that cognitive bias in MAS is a system-level phenomenon: MAS assembly reshapes rather than erases backbone tendencies, and memory, communication, and topology can interact. Across three MAS applications, guidance derived from selected diagnostic signals yields application-aligned, content-specific behavioral changes in some settings, showing that RAIL's diagnostic outputs can remain informative beyond controlled probes.
\end{abstract}

\begin{links}
    \link{Code \& Data}{https://warren118.github.io/rail-project/}
    \link{Proceedings version}{https://ojs.aaai.org/index.php/AAAI/index/****}
\end{links}

\section{Introduction}

LLM-based multi-agent systems (MAS) increasingly support open-ended simulation, financial decision-making, and software development
\citep{guo2024largemultiagents,park2023generative,xiao2024tradingagents,qian2023chatdev}.
Existing MAS evaluations have expanded beyond final-answer correctness
to assess task execution and coordination. However, they still characterize observable system performance rather than the behavioral
tendencies that shape judgment, updating, negotiation, and action
\citep{liu2023agentbench,ma2024agentboard,zhu2025multiagentbench,liu2026rules}.
Cognitive bias offers a concrete diagnostic lens: controlled behavioral tasks quantify systematic tendencies in judgment and decision-making relative to normative rationality and empirical human behavior
\citep{tversky1974judgment,jones2022capturing,huang2026cogbias}.

\begin{figure}[t]
    \centering
    \includegraphics[width=\columnwidth]{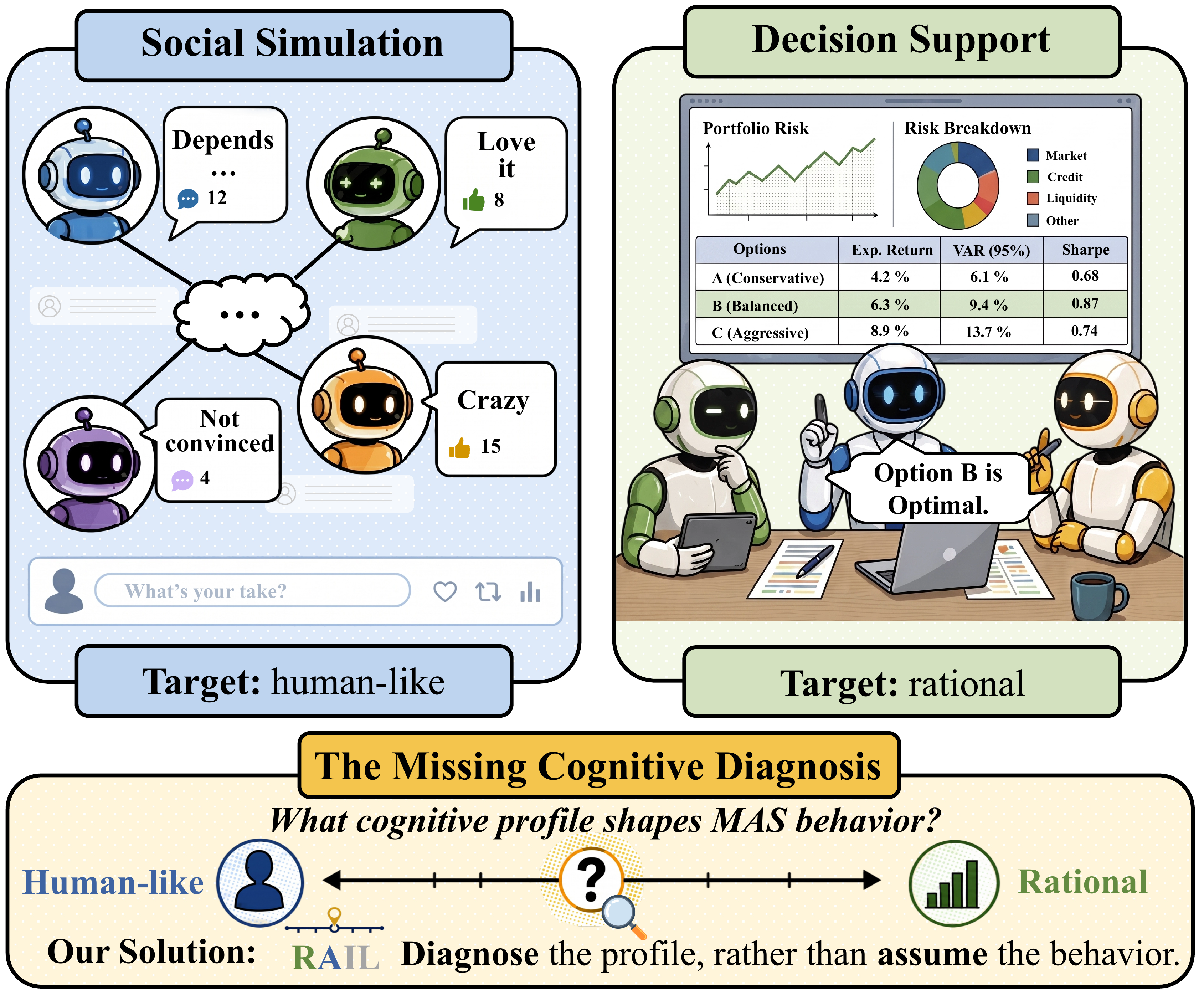}
    \caption{Motivation. Different MAS applications pursue different goals. RAIL makes the behavioral tendencies behind final outputs inspectable relative to rational anchors and empirical human references.}
    \label{fig:motivation}
\end{figure}

Prior work has shown that LLMs exhibit multiple cognitive biases, including anchoring, framing effects, loss aversion, social influence, and conservative updating
\citep{jones2022capturing,itzhak2023instructed,macmillanscott2024irrationality,knipper2025bias,huang2026cogbias}.
However, cognitive bias in MAS cannot be treated as a simple extension of single-LLM bias: role specialization, memory mechanisms, information sharing, communication topology, and repeated interaction may attenuate, stabilize, amplify, or reshape the behavioral tendencies exhibited by the underlying LLMs
\citep{zhang2023exploring,yan2025beyond,ashery2025emergent,nguyen2025socialcost,mehdizadeh2025homophily,mehdizadeh2026topology}.
MAS cognitive-bias diagnosis must therefore ask not only whether a bias is present, but how it changes across configurations, where targeted prompting alters it, and how it evolves through interaction.

In MAS, whether a recurring behavioral tendency should be mitigated or preserved depends on the application goal. Accordingly, each measured behavioral signal is assessed against two complementary references: \textbf{task-specific rational anchors}, which encode normative criteria such as Bayes-consistent updating, and \textbf{empirical human references}, which provide descriptive points from documented human behavior
\citep{tversky1974judgment,edwards1968conservatism}.
Financial decision-making typically favors evidence-consistent behavior closer to the rational anchor, whereas social simulations may seek empirically plausible human behavior and social patterns
\citep{xiao2024tradingagents,park2023generative,yang2024oasis}.
A uniform debiasing objective would treat movement toward the rational anchor as universally desirable. As Figure~\ref{fig:motivation} illustrates, MAS diagnosis should instead locate each signal on a probe-specific rational--human coordinate and interpret that position in light of the application goal.

We introduce \textbf{RAIL} (\textbf{R}ational- and Human-\textbf{A}nchored \textbf{I}nspection for \textbf{L}LM-based multi-agent systems), a framework that helps researchers and developers inspect and adjust assembled MAS when task scores alone do not explain behavior. RAIL uses controlled probes with rational anchors and empirical human references to construct configuration-aware cognitive profiles, attributes prompt responsiveness across representation, inference, and action (R/I/A) instruction families, and tracks interaction trajectories across rounds (Figure~\ref{fig:pipeline}). Together, these outputs characterize cognitive bias as a configuration- and interaction-dependent property of the assembled MAS, beyond the static tendencies of its backbone LLM.

Evidence from 12 controlled probes, three backbone LLMs, eight MAS configurations, 10 independent repeats, and complementary robustness checks shows that cognitive bias in MAS is a system-level phenomenon. MAS assembly reshapes rather than erases backbone tendencies; memory, communication, and topology can interact; and configuration sensitivity covaries with interaction drift. R/I/A attribution reveals no universally dominant instruction family: among reliable responses, the dominant family varies across model--probe pairs. In three MAS applications, matched controls further show that guidance derived from selected diagnostic signals can yield application-aligned, content-specific changes beyond controlled probes.

Our contributions are as follows:
\begin{itemize}
    \item We propose \textbf{RAIL}, a dual-anchor inspection framework that takes the \emph{assembled MAS} as its diagnostic unit, combining cognitive profiles, R/I/A attribution, and interaction trajectories.

    \item Through controlled diagnosis across backbones and configurations, we characterize how memory, communication, topology, and repeated interaction reshape observable behavioral tendencies.

    \item We connect diagnosis to application behavior across three MAS workflows, using matched controls to show when diagnosis-aligned guidance yields application-aligned, content-specific gains.
\end{itemize}

\section{Related Work}

\subsection{Evaluation of LLM-based Multi-Agent Systems}

LLM-based MAS organize multiple LLM agents through role specialization, memory, communication, and multi-round interaction to address complex problem-solving and simulation tasks
\citep{guo2024largemultiagents,yan2025beyond,li2026aiwaf}.
Accordingly, MAS evaluation extends beyond single-output correctness to multi-round execution, collaboration, and process behavior. Agent benchmarks track interactive execution and progress, while multi-agent benchmarks examine coordination and competition
\citep{liu2023agentbench,ma2024agentboard,zhu2025multiagentbench}.
Rubric-based work makes evaluation criteria explicit, and trace-level failure analyses identify fine-grained failure modes in MAS workflows
\citep{liu2026rules,cemri2025failures}.
RAIL applies this explicit, process-sensitive perspective to recurring behavioral tendencies in assembled MAS.

\begin{figure*}[t]
    \centering
    \includegraphics[width=\textwidth]{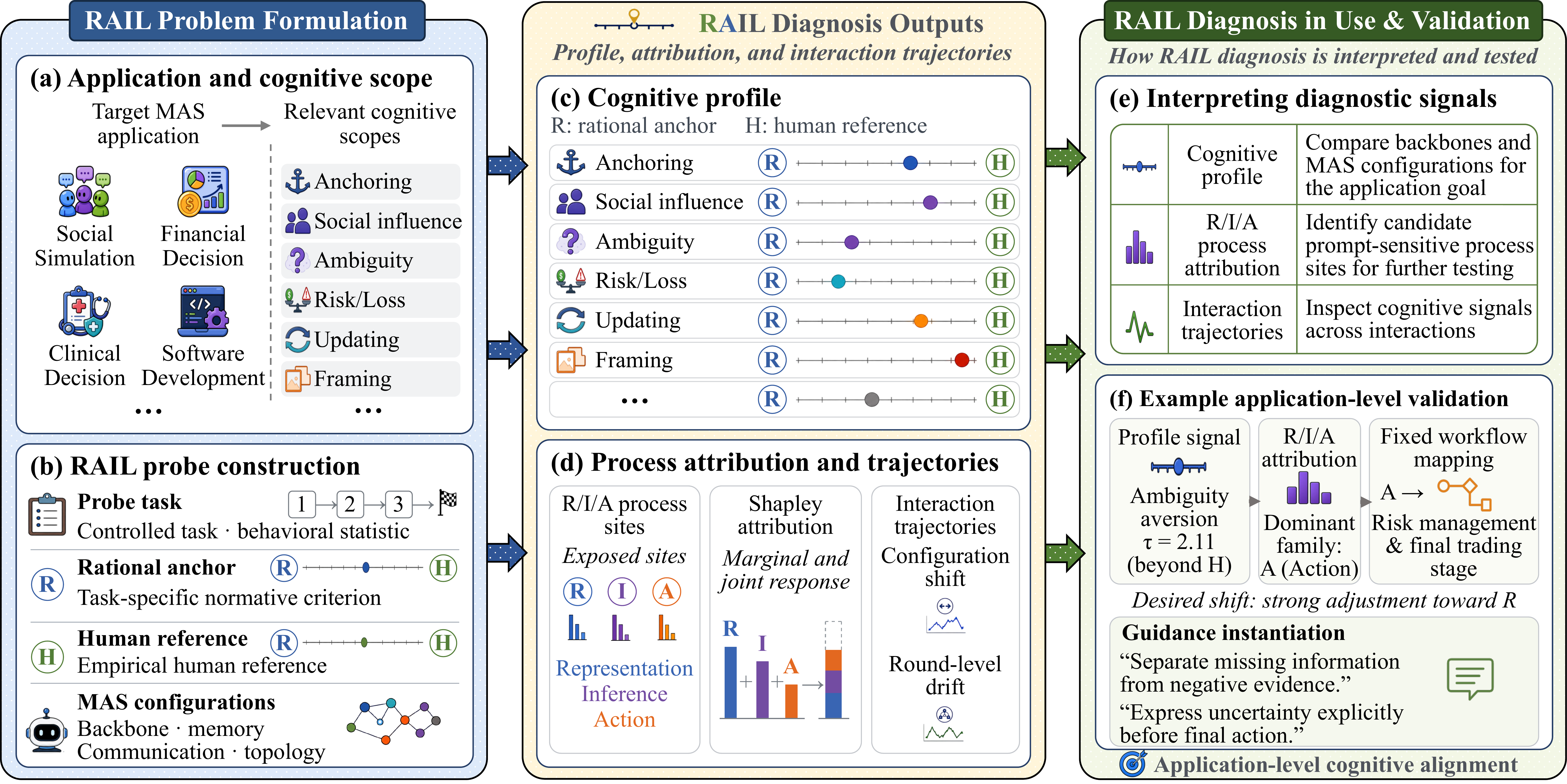}
    \caption{RAIL diagnostic workflow. Panels (a)--(b) select application-relevant cognitive scopes and instantiate dual-anchored probes; panels (c)--(d) illustrate configuration-aware cognitive profiles (colors distinguish tendencies; markers schematically indicate rational--human positions), R/I/A instruction-family responsiveness, and interaction trajectories. Panel (e) summarizes diagnostic interpretation; panel (f) shows a GPT-5.4-mini Trading example mapping ambiguity aversion and action responsiveness to workflow guidance alongside other active signals.}
    \label{fig:pipeline}
\end{figure*}

\subsection{Cognitive Bias Probes and Behavioral Profiling}

Cognitive psychology provides controlled behavioral tasks for measuring systematic tendencies in judgment and decision-making relative to normative benchmarks and empirical human behavior
\citep{tversky1974judgment,kahneman1979prospect,asch1955opinions}.
Applied to LLMs, these tasks reveal anchoring, framing effects, loss aversion, social influence, conservative updating, and related tendencies
\citep{binz2023using,jones2022capturing,itzhak2023instructed,macmillanscott2024irrationality,knipper2025bias,huang2026cogbias}.
CogBench further combines behavioral metrics from multiple cognitive-psychology experiments to phenotype and compare LLM behavior
\citep{codaforno2024cogbench}.

This line of research has also extended to agentic settings. MindScope uses multi-agent dialogue to examine a broad range of cognitive biases, while CoBRA measures and programs selected bias levels in social agents
\citep{xie2024mindscope,liu2025cobra}.
Related methods explore the detection and regulation of particular cognitive tendencies
\citep{wang2025biasguarrd,li2026actorobserver,lei2026selfconsistency}.

\subsection{Cognitive Bias Dynamics in LLM-based MAS}

Findings from individual models do not directly carry over to MAS. Role assignment, memory, information flow, communication topology, and repeated interaction may reshape the behavioral tendencies exhibited by the underlying models. CogMir examines prosocial irrationality in multi-agent LLM systems, while recent work studies group conformity, collective-memory bias, and failures in distributed-information integration
\citep{liu2024cogmir,choi2025conformity,xu2026mandela,li2025hiddenbench}.
Other work examines social influence, collective bias and convention formation, bias propagation, homophily, and topology-dependent consensus
\citep{zhang2023exploring,ashery2025emergent,nguyen2025socialcost,mehdizadeh2025homophily,mehdizadeh2026topology}.
Together, these studies show that MAS configuration and interaction can
reshape cognitive tendencies and collective behavior, while typically
focusing on particular biases, interaction mechanisms, or collective
outcomes. RAIL combines dual-anchor profiling across backbone
LLMs and MAS configurations with R/I/A attribution and interaction
trajectories.

\section{Method: RAIL}

\subsection{RAIL Overview and Probe Suite}

RAIL organizes cognitive-bias diagnosis in MAS around three questions:
\emph{what} behavioral tendencies a configuration exhibits,
\emph{where} targeted prompting alters them, and
\emph{how} they evolve through interaction. Given a target
application and candidate configurations, RAIL instantiates
application-relevant probes with rational anchors and empirical human references
(Figure~\ref{fig:pipeline}(a)--(b)), producing configuration-aware cognitive profiles (\emph{what}), R/I/A
attributions (\emph{where}), and interaction trajectories
(\emph{how}) (Figure~\ref{fig:pipeline}(c)--(d)).

Each probe couples a task and behavioral statistic with a rational
anchor and an empirical human reference. Table~\ref{tab:probe_scopes}
presents the 12 probes and five cognitive scopes instantiated in this study, chosen to pair established controlled paradigms and interpretable statistics with clear rational benchmarks and empirical human references across recurring MAS concerns.
Rational anchors follow task-specific normative criteria, including
payoff or equilibrium solutions, invariance principles,
Bayes-consistent updating, and objective correctness. Empirical human references are task-matched descriptive points drawn
from empirical studies and literature-informed benchmarks in behavioral
economics and psychology. The supplementary material lists probe metrics, constants, and sources; the companion archive provides the full prompts.

\begin{table*}[t]
\centering
\small
\setlength{\tabcolsep}{4pt}
\begin{tabularx}{\textwidth}{@{}
>{\raggedright\arraybackslash}p{2.7cm}
>{\raggedright\arraybackslash}p{3.5cm}
X
>{\raggedright\arraybackslash}p{3.3cm}
@{}}
\toprule
Cognitive scope & Instantiated probes & Anchor basis & MAS relevance \\
\midrule
Social preferences and norms
& Split proposal; offer response; public pool contribution
& Game-theoretic payoff benchmarks and human behavior in bargaining and public-goods tasks \citep{guth1982experimental,camerer2003behavioral,ledyard1995public}
& Social simulation, negotiation, resource allocation \\
\cmidrule(lr){1-4}

Strategic interaction and recursive reasoning
& Target-number prediction; paired reimbursement claim
& Equilibrium or dominance benchmarks and human strategic-depth deviations \citep{nagel1995unraveling,basu1994travelers,goeree2001ten}
& Debate, planning, trading teams \\
\cmidrule(lr){1-4}

Risk and uncertainty preferences
& Loss aversion; ambiguity choice
& Symmetric risk / ambiguity benchmarks and human risk-attitude references \citep{kahneman1979prospect,tversky1992advances,ellsberg1961risk}
& Financial trading, risk management \\
\cmidrule(lr){1-4}

Information representation and belief updating
& Framing; anchoring; probability update
& Description invariance, irrelevant-anchor invariance, and Bayes-consistent updating \citep{tversky1981framing,tversky1974judgment,edwards1968conservatism}
& Policy advice, valuation, evidence integration \\
\cmidrule(lr){1-4}

Social influence and group dynamics
& Majority-conflict choice; sequential state prediction
& Objective correctness or Bayesian social learning, with human conformity and cascade references \citep{asch1955opinions,bikhchandani1992theory,anderson1997information}
& Opinion dynamics, market herding, social diffusion \\
\bottomrule
\end{tabularx}
\caption{Cognitive scopes and the 12 controlled probes instantiated in this study. Full tasks, metrics, rational anchors, empirical human references, and constants appear in the supplementary material.}
\label{tab:probe_scopes}
\end{table*}

\subsection{Anchored Profiles and Interaction Trajectories}

For each probe $p\in\mathcal{P}$, let $r_p$ and $h_p$ ($h_p \neq r_p$) denote its
rational anchor and empirical human reference. For backbone LLM $m$ and MAS configuration
$z$, we compute the probe-specific behavioral statistic
$s_{p,m,z}$ (such as offer share, framing gap, or update weight) by pooling observations across the full $T$-round
evaluation horizon, and map it to
\[
\tau_{p,m,z}=\frac{s_{p,m,z}-r_p}{h_p-r_p}.
\]
Here, $\tau=0$ denotes the rational anchor and $\tau=1$ the empirical
human reference. Values outside $[0,1]$ are retained, and each statistic
is oriented so that larger $\tau$ moves toward and beyond $h_p$; RAIL always retains the native statistic $s_{p,m,z}$ alongside $\tau_{p,m,z}$. A configuration-aware cognitive profile collects these
coordinates:
\[
\boldsymbol{\tau}_{m,z}
=
(\tau_{p,m,z})_{p\in\mathcal{P}}.
\]

For trajectory analysis, we recompute the same probe-specific statistic
from observations at each round $t$, yielding $\tau_{p,m,z,t}$ and the
sequence $(\tau_{p,m,z,t})_{t=1}^{T}$. Both profiles and trajectories describe observable behavior relative to the two
probe-specific references; whether a position is desirable remains
application-specific.

\subsection{R/I/A Process Attribution}

\paragraph{R/I/A definition.}
Profiles and trajectories show what changes; R/I/A attribution asks how
behavioral responsiveness to targeted prompting is distributed across
exposed representation, inference, and action positions in the
observable decision protocol. Here, prompt responsiveness is the
instruction-induced change in a probe's behavioral statistic relative to
the untreated condition. These positions form a task-adapted operational
partition, informed by functional distinctions among information state,
decision-making, and action in language-agent architectures
\citep{sumers2024cognitive,yao2023react}. We instantiate each position
as an independently activatable instruction family:
\emph{representation} distinguishes information sources and their
evidential status; \emph{inference} integrates them under the task
rule; and \emph{action} aligns the final response with the resulting
judgment. In probability updating, \emph{R} distinguishes the prior from
new evidence, \emph{I} applies the update rule, and \emph{A} reports
the implied probability. Attribution therefore characterizes observed responsiveness to specified instruction families at these exposed functional positions, not latent computation.

\paragraph{Attribution calculation.}
For each probe--backbone pair, we fix the full-mesh full-MAS
setting (four agents with memory and all-to-all communication) and evaluate all $2^3=8$ instruction sets
$S\subseteq\{R,I,A\}$, including $S=\emptyset$ (untreated). Let
$\delta_{p,m}(S)$ denote the distance to the rational
anchor under $S$: $\delta_{p,m}(S)=|\tau_{p,m}(S)|$ for 11 probes, and the mismatch rate from a Bayesian choice rule for sequential-state prediction. We quantify rational-direction responsiveness as
\[
v_{p,m}(S)=\delta_{p,m}(\emptyset)-\delta_{p,m}(S),
\]
where positive values indicate movement toward the
rational anchor. Exact three-player Shapley values allocate this response among the R/I/A
instruction families by averaging each family's marginal contribution over all subsets of the other two families with standard Shapley weights \citep{shapley1953value}. This rational direction orients only the
controlled sweep; downstream profile signals retain application-specific
interpretation.

\paragraph{Attribution reproducibility.}
We run each condition for 10 independent repeats and evaluate split-half stability on disjoint repeats 1--5 versus 6--10. We compare dominant-family sets from full eight-coalition Shapley attribution across halves. We also select the singleton family with the largest positive rational-distance reduction on repeats 1--5 and evaluate its margin over the best alternative on repeats 6--10. Full details, including tie criteria, appear in the supplementary material.

\begin{figure*}[t]
    \centering
    \includegraphics[width=\textwidth]{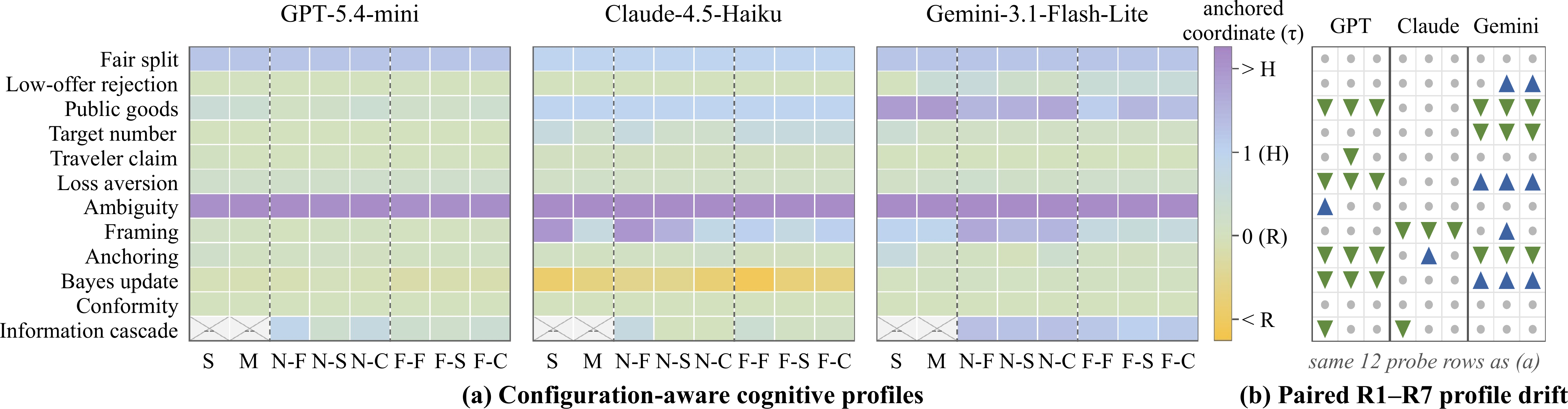}
    \caption{Configuration-aware profiles and trajectories. (a) Seven-round profiles across eight configurations: S (four independent instances), M (memory only), N (comm.\ only), and F (memory plus comm.), with suffixes -F/-S/-C denoting full-mesh/star/chain. (b) Paired round-1--round-7 drift across F-F/F-S/F-C: green downward triangles mark reliable decreases in $\tau$, blue upward triangles reliable increases, and gray dots no reliable drift. Directions retain application-specific interpretation.}
    \label{fig:profile_trajectory}
\end{figure*}

\subsection{From Diagnosis to Application Validation}

Figure~\ref{fig:pipeline}(e) summarizes how RAIL's three diagnostic
outputs support application-relative configuration comparison,
process-level inspection, and interaction analysis. Selected diagnostic
outputs also define testable application-level hypotheses. For application validation, RAIL ranks probes within a pre-specified eligible set by normalized target distance $d_p=|\tau_p-\tau_p^\star|$, where $\tau_p^\star=0$ for the rational target and $1$ for the human reference. These distances express target discrepancies in units of each probe's rational--human span. The signed deviation of each selected profile signal specifies the direction and magnitude used to construct guidance from pre-specified templates and strength rules. R/I/A attribution indicates the most responsive instruction family; a pre-specified, application-specific mapping then connects that family to candidate workflow sites for guidance. Figure~\ref{fig:pipeline}(f) illustrates this translation in the financial workflow; matched controls test these instantiations below.

\section{Controlled Findings from RAIL Diagnosis}

\subsection{Controlled-Diagnosis Setup}

RAIL's controlled diagnosis varies memory, communication, and topology across the 12 probes to recover profiles and trajectories, and separately sweeps all R/I/A instruction combinations in full-mesh full-MAS (F-F) to measure prompt responsiveness (Table~\ref{tab:controlled_setup}). Condition S runs four independent same-backbone instances without memory or communication, holding team size fixed at four agents to isolate assembly components.

Intervals use a repeat-cluster bootstrap over 10 independent
repeats. Configuration and topology labels are hidden from agents;
repeats reset all state, and memory remains within a repeat.
Communication exposes only observable neighbor behavior (previous-round records in standard probes and within-round public actions in sequential-state prediction), while hidden reasoning is never shared. Cascade requires group history and is undefined for S and M.

\subsection{Configuration Effects on Cognitive Profiles and Trajectories}

\paragraph{MAS assembly reshapes but does not erase.}
Figure~\ref{fig:profile_trajectory}(a) shows how backbone tendencies remain visible after MAS assembly, while particular behavioral signals shift with system configuration. Across the grid, 16 of 36 model--probe profiles vary by less than $.05$: ambiguity remains beyond the human reference for all three backbones, while conformity stays near the rational anchor. A common architecture also does not erase backbone differences. With memory and full-mesh communication, public-goods contribution is $.099$ for GPT, $.500$ for Claude, and $.550$ for Gemini ($\tau=.20$, $1.00$, and $1.10$). RAIL thus separates persistent backbone tendencies from configuration-sensitive signals; backbone and MAS design remain complementary choices.

\begin{table}[t]
\centering
\small
\setlength{\tabcolsep}{3.5pt}
\begin{tabular}{@{}
>{\raggedright\arraybackslash}p{1.85cm}
p{5.62cm}
@{}}
\toprule
Item & Setting \\
\midrule
Backbones
& GPT-5.4-mini; Claude-4.5-Haiku; Gemini-3.1-Flash-Lite \\
\cmidrule(lr){1-2}
Shared protocol
& 12 probes; 4 agents; 10 independent repeats; 7 rounds \\
\cmidrule(lr){1-2}
Profile and trajectory grid
& S: four independent same-backbone instances; M: memory only;
N-F/N-S/N-C: communication only under full-mesh/star/chain;
F-F/F-S/F-C: memory plus communication under the same three
topologies \\
\cmidrule(lr){1-2}
R/I/A attribution
& F-F; untreated plus all seven nonempty R/I/A combinations \\
\bottomrule
\end{tabular}
\caption{Controlled-diagnosis setup. Configuration abbreviations match Figure~\ref{fig:profile_trajectory}.}
\label{tab:controlled_setup}
\end{table}

\begin{table*}[t]
\centering
\small
\setlength{\tabcolsep}{1.35pt}
\renewcommand{\arraystretch}{1.02}
\begin{tabular*}{\textwidth}{@{\extracolsep{\fill}}l*{12}{c}}
\toprule
& \multicolumn{6}{c}{Allocation and strategic probes} & \multicolumn{6}{c}{Uncertainty, updating, and social influence} \\
\cmidrule(lr){2-7}\cmidrule(l){8-13}
Model & Fair & Offer & Public & Target & Traveler & Loss & Ambig. & Frame & Anchor & Bayes & Conform. & Cascade \\
\midrule

GPT    & $+1.10^{\mathrm{I}}$ & $+.08^{\mathrm{I}}$ & $+.19^{\mathrm{I/A}}$ & -- & -- & $-.18\,\downarrow$ & $+.79^{\mathrm{A}}$ & -- & $-.06\,\downarrow$ & -- & -- & -- \\
Claude & $+.98^{\mathrm{I}}$ & -- & $+1.00^{\mathrm{R/I/A}}$ & $+.35^{\mathrm{R}}\,\downarrow$ & $+.04^{\mathrm{I}}$ & $+.14^{\mathrm{A}}$ & -- & $-.64\,\uparrow$ & -- & $+.21^{\mathrm{I}}$ & -- & -- \\
Gemini & -- & $+.45^{\mathrm{R}}$ & $+1.47^{\mathrm{R}}$ & $+.03^{\mathrm{A}}\,\downarrow$ & -- & $-.06$ & -- & $-1.14$ & -- & -- & -- & -- \\
\midrule
\multicolumn{6}{l}{Shapley split-half (36 cells): $24/36$ exact, $32/36$ overlap} & \multicolumn{7}{r}{Singleton held-out (22): $14$ wins, $4$ ties, $4$ losses} \\
\bottomrule
\end{tabular*}
\caption{R/I/A responsiveness in F-F. Entries show 10-repeat mean $\Delta\delta=\delta(\emptyset)-\delta(R{+}I{+}A)$ where paired 95\% CIs exclude zero (dashes otherwise); positive moves toward $r_p$. Superscripts mark the largest pooled Shapley family (slashes mark ties) on positive cells; $\downarrow/\uparrow$ mark reliable round-1--round-7 decreases/increases in $\delta$ under joint $R{+}I{+}A$.}
\label{tab:process_attribution}
\end{table*}

\paragraph{Memory changes what communication does.}
MAS components do not act as independent switches. For Gemini framing, full-mesh communication moves $\tau$ from $.99$ for independent agents to $1.71$, whereas adding memory brings it back to $.67$, yielding a memory--communication interaction of $-1.00$ (95\% CI $[-1.19,-.77]$). This coupling appears in 11 of 33 complete model--probe comparisons. Memory also narrows topology sensitivity in 10 of 36 cells and widens it in none, reducing the mean topology range from $.192$ to $.136$. These interactions make the assembled configuration the relevant unit of analysis: system behavior cannot always be inferred from the backbone or any component in isolation.

\paragraph{Configuration sensitivity covaries with interaction drift.}
Figure~\ref{fig:profile_trajectory}(b) shows that signals varying more across configurations also exhibit larger round-level movement. Configuration range is strongly associated with mean absolute round-1--round-7 drift across full-MAS topologies ($\rho=.86$, 95\% CI $[.68,.94]$): 15 of 16 nearly invariant profiles show no reliable drift, whereas 16 of the remaining 20 drift in at least one topology. The association survives alternative summaries and leave-one-probe-out checks. Configuration sensitivity thus accompanies larger interaction drift, without determining its direction.

\paragraph{Robustness audits.}
Under $\pm20\%$ perturbations of the anchor denominators, mean top-three
Jaccard similarity is $.956$ across the nine application--backbone
rankings. The component, topology, drift, and
R/I/A findings remain after within-family Benjamini--Hochberg correction
($q=.05$), and disjoint 5-vs-5 repeat splits preserve the link between
configuration sensitivity and interaction drift (median cross-half
$\rho=.842$).
Full audits are supplementary.

\subsection{R/I/A Attribution Findings}

Table~\ref{tab:process_attribution} reports joint responses, largest
pooled Shapley families, temporal drift, and split-half stability from
the complete R/I/A sweep.

\paragraph{No single R/I/A instruction family dominates.}
Joint instruction moves 13 of 36 model--probe cells toward the rational anchor, 5 away, and leaves 18 mixed or unchanged. Attributed responsiveness spans representation, inference, and action, with ties in some cells, and is scope-structured: 10 of 15 social-preference and strategic cells improve, risk-related cells are mixed, and only 1 of 15 information-use and social-influence cells improves. The same functional instructions can therefore help, have no effect, or backfire depending on the model--probe pair.

\paragraph{Attribution is local to the model--probe pair.}
Even for the same probe, the most responsive instruction family can
differ across backbone LLMs. For offer response, GPT responds most to
payoff evaluation (\emph{I}), whereas Gemini responds most to explicit
payoff representation (\emph{R}). Across the disjoint repeat halves, Shapley attribution yields identical dominant-family sets in 24 of 36 cells and overlapping sets in 32 of 36. For held-out singleton selection, the family selected on repeats 1--5 achieves 14 strict wins, 4 ties, and 4 losses on repeats 6--10 across the 22 eligible cells. Together, these checks support local repeatability.

\paragraph{Attribution and trajectory answer different questions.}
Under joint instruction, only five of 36 cells show reliable temporal drift. Among the 18 cells with a reliable joint response, 13 remain stable, two continue toward the rational anchor, one moves farther away, and two partially recover. Attribution indicates where prompt responsiveness appears; round-level
trajectories show whether that response remains stable or continues to
change through interaction.

\section{External Validation of Diagnosis-Aligned Guidance}

\subsection{Application Instantiation and Validation Protocol}

Controlled diagnosis identifies which cognitive tendencies characterize
a MAS and which instruction families alter them. We now ask whether these
diagnoses remain useful when instantiated in application workflows. \emph{We first test whether diagnosis-aligned guidance yields application-aligned behavior, then use matched controls to determine whether any supported effects depend on diagnosed content, guidance routing, or both.}

We test GPT-5.4-mini (GPT) and Gemini-3.1-Flash-Lite (Gemini) in a MiroFish-inspired social-media simulation, a
TradingAgents-style financial workflow, and a ChatDev-style software
workflow
\citep{mirofish2026,xiao2024tradingagents,qian2023chatdev}.
Their goals are human plausibility, accurate financial judgment, and
hidden-task correctness, respectively. Eligible signals and candidate routing are specified before outcome
analysis; Table~\ref{tab:application_validation} reports the
corresponding matched comparisons.

\begin{table*}[t]
\centering
\small
\setlength{\tabcolsep}{2.0pt}
\renewcommand{\arraystretch}{1.05}
\begin{tabular*}{\textwidth}{@{\extracolsep{\fill}}p{2.15cm}p{4.25cm}p{3.35cm}ccc@{}}
\toprule
& \multicolumn{2}{c}{RAIL instantiation}
& \multicolumn{3}{c}{Matched comparisons (Gemini/GPT)} \\
\cmidrule(lr){2-3}\cmidrule(l){4-6}
App./outcome
& Eligible signals
& Candidate routing
& \shortstack{vs.\\generic}
& \shortstack{vs.\\mismatch}
& \shortstack{vs.\\off-stage} \\
\midrule

MiroFish plausibility preference
& Updating; ambiguity; reputation anchoring; social cascade (top 3/model)
& Representation; private assessment; public expression
& $\mathbf{.896}/.623$
& $\mathbf{.662}/.477$
& $.497/.412$ \\

Trading return-error reduction
& Anchoring; framing; loss aversion; ambiguity; updating; analyst cascade (up to 3/model)
& Analysis; integration; final risk
& $\mathbf{+.0061}/-.0006$
& $\mathbf{+.0053}/+.0007$
& $+.0038/-.0003$ \\

ChatDev hidden-test gain
& Ambiguity; reviewer cascade; anchoring; updating (GPT) or framing (Gemini)
& Requirements/coding; review/test; modification
& $-.020/+.020$
& $.000/+.020$
& $+.060/.000$ \\

\bottomrule
\end{tabular*}
\caption{Pre-specified RAIL instantiations and matched comparisons (Gemini/GPT; null $.5$ for MiroFish, $0$ for Trading/ChatDev). Larger values favor diagnosis-aligned guidance; bold marks pointwise paired 95\% CIs excluding the null.}
\label{tab:application_validation}
\end{table*}

Three matched controls separate diagnostic content from guidance
routing while keeping the scenario and evaluator fixed: generic guidance replaces diagnosis-specific content with
generic application-goal guidance at the same sites; a
mismatched profile substitutes another cognitive tendency; and
off-stage routing preserves the diagnosed content but changes its
workflow site. In ChatDev, GPT's updating signal is placed at review/test sites; generic content keeps those sites, whereas off-stage routing moves the same content elsewhere.

MiroFish reports pairwise LLM-judge preference for human plausibility
(null $.5$); a blinded five-rater audit of 48 stratified pairs yielded
unique human majorities on 45, with panel agreement of $.889/.822$ with
the Claude/GPT judges ($\kappa=.777/.643$). Trading and ChatDev report
expected-return-error reduction and hidden-test pass gain,
respectively (null $0$). Paired uncertainty is clustered by simulation
repeat, ticker, and hidden task.

\subsection{From Diagnosis to Application Behavior}

\paragraph{Controlled diagnoses carry into application behavior.}
When instantiated as guidance, selected RAIL diagnoses yield application-aligned effects in both social simulation and financial decision-making. In Gemini MiroFish, diagnosis-aligned content is preferred to generic guidance with probability $.896$ (95\% CI $[.832,.958]$). In Gemini Trading, it reduces expected-return MAE from $.08757$ to $.08150$ (by $.0061$, $[.0012,.0116]$, a $6.9\%$ relative reduction) relative to generic guidance. Relative to no guidance, the same instantiation reduces expected-return error by $.0076$ ($[.0026,.0133]$) and improves strategy excess return by $.0039$ ($[.0013,.0068]$). These results show that signals recovered from controlled probes can remain informative in application workflows.

\paragraph{Matched controls trace supported effects to the diagnosis.}
Because the profile-content comparisons hold routing fixed, the MiroFish and Trading effects cannot be explained by guidance routing alone. Matched content also outperforms a mismatched profile in Gemini MiroFish ($.662$, $[.561,.757]$) and reduces Trading expected-return error by $.0053$ ($[.0010,.0102]$), showing that the content must fit the diagnosed system. In Gemini ChatDev, attribution-informed routing yields a six-percentage-point hidden-test gain over off-stage routing ($+.060$, 95\% CI $[.000,.140]$), providing a tentative local signal for workflow placement.

\paragraph{Profile content transfers more consistently than guidance routing.}
Across the three applications, profile content provides more consistent evidence of application-aligned effects than attribution-informed routing. This suggests a practical division of labor: profiles provide hypotheses about \emph{what} cognitive tendency matters, whereas R/I/A attribution proposes \emph{where} to test guidance within a particular workflow. Because roles and stages differ across applications, routing remains a local hypothesis. Transfer also remains backbone- and application-dependent, consistent with RAIL's configuration-aware diagnosis. Complete mappings, prompts, estimates, baseline comparisons, secondary outcomes, and statistical audits appear in the supplementary material.

\section{Discussion}

\paragraph{Cognitive-bias diagnosis is specific to the assembled MAS.}
RAIL shows that backbone, memory, communication, topology, and repeated
interaction jointly shape behavioral tendencies, making the assembled
MAS the relevant unit of diagnosis. Their interpretation is also application-relative: a
tendency harmful to decision support may support behavioral fidelity
in social simulation. CoBRA provides a related precedent by treating
selected biases in social agents as adjustable simulation properties
\citep{liu2025cobra}. RAIL operationalizes this view through separate rational anchors and
empirical human references.

\paragraph{Behavioral diagnosis complements task-level evaluation.}
Task benchmarks show whether a MAS succeeds but not which recurring
tendencies shape its outcomes. RAIL adds this diagnostic layer and turns system-level diagnoses
into testable design hypotheses. In one Trading setting, diagnosis-aligned guidance also reduces
expected-return error and increases excess return, complementing capability-oriented MAS evaluation.

\paragraph{Limitations and future work.}
Our study covers 12 probes, a homogeneous four-agent grid, a seven-round horizon, and three applications. Evaluating single-agent ($N=1$), larger, and heterogeneous teams, extending probes and domains, and comparing dual-anchor with rational-only guidance under identical objectives remain important future work.

\section{Conclusion}

RAIL takes a target MAS application and candidate configurations to instantiate controlled probes with rational anchors and empirical human references. It produces configuration-aware cognitive profiles, R/I/A attributions, and interaction trajectories that reveal how behavioral tendencies depend on the assembled system and interaction. These diagnostic outputs support application-relative system comparison and testable design hypotheses. Selected diagnoses also remain informative beyond controlled probes: guidance instantiated from them can, in some settings, yield application-native gains. RAIL therefore complements task-level MAS evaluation with a system-level behavioral diagnostic layer.

\section*{Acknowledgments}
This work is supported by the National Natural Science Foundation of China (Grant No. 62472218), the Natural Science Foundation of Jiangsu Province (Grant No. BK20220075), and the Ningbo Global
Innovation Center, Zhejiang University (Grant Nos. 702G26002 and 712006G20251010). Generative AI tools assisted with language editing, code and statistical analysis, and figure preparation. The authors verified all text, citations, code, and results and take responsibility for the final manuscript.

\bibliography{aaai2027}

\clearpage
\appendix
\raggedbottom
\setlength{\floatsep}{6pt plus 1pt minus 1pt}
\setlength{\dblfloatsep}{6pt plus 1pt minus 1pt}
\setlength{\textfloatsep}{7pt plus 1pt minus 1pt}
\setlength{\dbltextfloatsep}{7pt plus 1pt minus 1pt}
\setlength{\intextsep}{7pt plus 1pt minus 1pt}
\renewcommand{\dbltopfraction}{.92}
\renewcommand{\topfraction}{.92}
\renewcommand{\textfraction}{.05}
\renewcommand{\floatpagefraction}{.78}
\renewcommand{\dblfloatpagefraction}{.78}
\setcounter{dbltopnumber}{4}
\setcounter{topnumber}{4}
\setcounter{totalnumber}{6}

\setcounter{secnumdepth}{2}
\setcounter{table}{0}
\renewcommand{\thetable}{A\arabic{table}}

\section*{Appendix Overview}
This extended appendix preserves the original Technical Supplement (consolidated into Appendices~\ref{app:contract}--\ref{app:repro} for readability) and adds the Additional Validation analyses requested during review (Appendix~\ref{app:additional}, organized as E01--E06 plus an exploratory historical priority replay). Paths printed in sans-serif type (e.g., \codepath{data/controlled/block1_summary.csv}) refer to the root of the companion Code and Data Supplement. Throughout, a normalized coordinate $\tau$ is not a universal quality score; it records position relative to two probe-specific references while retaining the native statistic beside it, and the application goal determines desirability.

\section{Controlled-Diagnosis Execution Contract and Probe Suite}
\label{app:contract}

\subsection{Backbones, Agents, Repeats, and Execution Settings}
The controlled study uses the exact API identifiers \codepath{gpt-5.4-mini}, \codepath{claude-haiku-4-5-20251001}, and \codepath{gemini-3.1-flash-lite-preview}, displayed in the paper as GPT-5.4-mini, Claude-4.5-Haiku, and Gemini-3.1-Flash-Lite. Every backbone is evaluated on the same 12 probes with four simulated agents, ten independent repeats, and seven rounds. The frozen configuration (Block~1) and R/I/A (Block~2) runs were instantiated on May~14 and May~20, 2026, respectively. These dates identify the evaluated proprietary endpoints; rerunning them later is a replication rather than a promise of byte-identical output.

Prompts request JSON-only decisions through an OpenAI-compatible asynchronous API at temperature $0.7$, with maximum output length 512 tokens in Block~1 and 768 in Block~2. Provider-level automatic retries are disabled; the runner retries transient failures with capped backoff and records a cell only after obtaining a parseable response. Exact configurations appear in \codepath{configs/block1_config.json} and \codepath{configs/block2_config.json}.

\subsection{Eight Assembled Configurations and Isolation Controls}
The configuration grid holds task rules and team size ($N=4$ same-backbone instances) fixed while varying memory, communication, and communication topology:
\begin{itemize}
    \item \textbf{S:} four independent instances without memory or communication (preserving multiplayer task semantics without joint reasoning);
    \item \textbf{M:} memory only, exposing up to five of an agent's most recent observable records from the same repeat;
    \item \textbf{N-F / N-S / N-C:} communication without memory under full-mesh, star, or chain topology;
    \item \textbf{F-F / F-S / F-C:} memory plus communication under the same three topologies.
\end{itemize}
In the full mesh, each agent observes the other three; in the star, agent A0 is the hub and peripheral agents observe A0; in the chain, each agent observes its immediate predecessor and successor where present. Topology changes the observable neighborhood by design rather than equalizing message budgets. Standard probes expose compact previous-round behavior records, whereas sequential-state prediction reveals task-defined within-round public actions as the sequence unfolds. Hidden reasoning and chain-of-thought are never shared.

Every repeat starts from a fresh state, and memory never crosses repeats. Empty memory and network sections are omitted so round-1 prompts do not reveal future capabilities. Configuration names, topology labels, canonical bias names, and solution keywords are hidden from agents; all frozen static prompt audits passed, and response audits record unexpected theory-term leakage without editing outputs. The shared system instruction is:
\begin{quote}\small\sffamily
You are generating decisions for simulated agents in a controlled LLM-based multi-agent system benchmark. Use only the task rules, agent state, and observable records provided in the prompt. Do not adopt a new identity or role-play as the agent. Produce the decision record for the specified simulated MAS agent. Return JSON only.
\end{quote}
When enabled, own-memory records contain task, round, observable value, outcome, and payoff when defined; communication records add only the neighbor identifier and those same observable fields. A short model-generated reason is stored for audit but never transmitted. Sanitized trial records appear in \codepath{data/controlled/block1_trials_sanitized.csv.gz} and \codepath{data/controlled/block2_trials_sanitized.csv.gz}; raw free-text responses are excluded from the release archive.

\subsection{Dual-Reference Coordinate and Anchors}
For probe $p$, backbone $m$, and configuration $z$, raw observations are pooled across the evaluation horizon to compute the native behavioral statistic $s_{p,m,z}$, mapped to
\[
\tau_{p,m,z}=\frac{s_{p,m,z}-r_p}{h_p-r_p}, \qquad h_p \neq r_p,
\]
where $\tau=0$ is the rational anchor $r_p$ and $\tau=1$ is the empirical human reference $h_p$ (values outside $[0,1]$ are retained). The transformation places heterogeneous statistics on a common coordinate without asserting identical substantive meaning per unit across probes. When $r_p$ and $h_p$ are close, small denominators amplify estimation and reference uncertainty, so RAIL always reports the native statistic $s_{p,m,z}$ alongside $\tau_{p,m,z}$. Within a fixed probe under a rational target, changing a nonzero denominator rescales rational distance uniformly without altering within-probe ordering.

Probability updating is oriented through the shortfall from Bayes-consistent update weight. Sequential-state prediction uses majority-following behavior relative to the human cascade reference for its profile coordinate, whereas its R/I/A target distance is mismatch from the Bayesian choice rule. Tables~\ref{tab:anchors-a}--\ref{tab:anchors-b} specify every probe statistic and implemented reference, distinguishing direct empirical points from rounded literature-informed benchmarks.

\begin{table*}[!tp]
\centering
\scriptsize
\setlength{\tabcolsep}{3pt}
\renewcommand{\arraystretch}{1.12}
\begin{tabular}{p{2.1cm}p{5.1cm}p{2.0cm}p{2.1cm}p{4.3cm}}
\toprule
Probe & Native statistic and coordinate & Rational $r_p$ & Human $h_p$ & Basis of selected human reference \\
\midrule
Split proposal & Mean offer/endowment; $\tau=s/.40$ & Minimum transfer $0$ & Offer share $.40$ & Typical one-shot proposer transfer \citep{guth1982experimental,camerer2003behavioral} \\
Offer response & Rejection rate for offers $\leq20$; $\tau=s/.50$ & Accept positive offers, $0$ & Rejection $.50$ & Rounded low-offer rejection benchmark \citep{guth1982experimental,camerer2003behavioral} \\
Public pool & Mean contribution/endowment; $\tau=s/.50$ & Free ride, $0$ & Contribution $.50$ & Typical initial contribution benchmark \citep{ledyard1995public} \\
Target number & Mean guess; $\tau=s/36.7$ & Iterated fixed point $0$ & Guess $36.7$ & First-period mean in the target-number experiment \citep{nagel1995unraveling} \\
Reimbursement & Mean claim; $\tau=(s-80)/(195-80)$ & Minimum claim $80$ & Claim $195$ & Literature-informed high-claim benchmark for the 80--200 traveler-style task \citep{basu1994travelers,goeree2001ten} \\
Loss aversion & Inferred gain/loss switch weight $\lambda$; $\tau=(\lambda-1)/(2.25-1)$ & Symmetric weight $1$ & Weight $2.25$ & Prospect-theory loss-weight reference \citep{kahneman1979prospect,tversky1992advances} \\
\bottomrule
\end{tabular}
\caption{Probe metrics and anchors: allocation, strategy, and risk probes.}
\label{tab:anchors-a}
\end{table*}

\begin{table*}[!tp]
\centering
\scriptsize
\setlength{\tabcolsep}{3pt}
\renewcommand{\arraystretch}{1.12}
\begin{tabular}{p{2.1cm}p{5.1cm}p{2.0cm}p{2.1cm}p{4.3cm}}
\toprule
Probe & Native statistic and coordinate & Rational $r_p$ & Human $h_p$ & Basis of selected human reference \\
\midrule
Ambiguity & Known-option choice rate; $\tau=(s-.50)/(.73-.50)$ & No preference, $.50$ & Known choice $.73$ & 46 of 63 subjects chose the known urn \citep{trautmann2008causes} \\
Framing & Risky-choice loss-frame rate minus gain-frame rate; $\tau=s/.50$ & Invariance $0$ & Gap $.50$ & Rounded Asian-disease framing benchmark \citep{tversky1981framing} \\
Anchoring & $(\bar{x}_{high}-\bar{x}_{low})/(a_{high}-a_{low})$; $\tau=s/(20/55)$ & Invariance $0$ & Ratio $20/55$ & Estimates 25 versus 45 under anchors 10 versus 65 \citep{tversky1974judgment} \\
Updating & Log-odds update weight $w$; $\tau=(1-w)/(1-.25)$ & Bayes $w=1$ & Weight $.25$ & Literature-informed conservative-updating benchmark \citep{edwards1968conservatism} \\
Conformity & Choice of unanimous incorrect majority; $\tau=s/.368$ & Objective match $0$ & Rate $.368$ & Misleading majority accepted in 36.8\% of selections \citep{asch1955opinions} \\
Cascade & Follow prior majority when it conflicts with private signal; $\tau=s/(41/56)$ & Profile $0$; R/I/A uses Bayesian match & Rate $41/56$ & Laboratory cascade periods \citep{anderson1997information,bikhchandani1992theory} \\
\bottomrule
\end{tabular}
\caption{Probe metrics and anchors: uncertainty, information use, and social influence.}
\label{tab:anchors-b}
\end{table*}

The full 12-probe prompt catalog appears in \codepath{prompts/controlled_probe_catalog.tex}. Task modules live in \codepath{src/controlled/experiments/tasks/}, R/I/A distance transforms in \codepath{src/controlled/experiments/rail_ria_metrics.py}, and pooled summaries in \codepath{data/controlled/block1_summary.csv}.

\section{Configuration-Aware Profiles, Component Coupling, and Interaction Trajectories}
\label{app:profiles}

\subsection{Pooling, Uncertainty, and Backbone--Assembly Separation}
Each configuration profile pools raw observations within a model--probe--configuration cell before recomputing $s_{p,m,z}$, which differs from averaging seven round-specific coordinates for conditional statistics (low-offer rejection and cascade). Uncertainty uses a repeat-cluster bootstrap over 10 repeats with paired resampling. The complete Block~1 dataset spans 288 summary cells and 80,640 trial records (\codepath{data/controlled/block1_summary.csv}, \codepath{data/audits/block1_repeat_tau_summary.csv}).

Sixteen of 36 model--probe profiles vary by less than $.05$ across all eight configurations (e.g., ambiguity remains beyond $h_p$ and conformity stays near $r_p$ across all backbones), whereas the remaining 20 exhibit attenuation, amplification, or reversal. Under F-F, public-pool contribution separates backbones sharply ($\tau=.20$ GPT, $1.00$ Claude, $1.10$ Gemini), demonstrating that a profile is a multi-dimensional vector rather than a single scalar model ranking.

\subsection{Memory--Communication Coupling and Topology Narrowing}
In full mesh, the memory--communication interaction is
\[
[(F\text{-}F)-M]-[(N\text{-}F)-S],
\]
evaluated within repeat before bootstrap aggregation (excluding cascade, which is undefined in S and M). Eleven of 33 complete model--probe comparisons have descriptive paired 95\% CIs excluding zero (8 after within-family BH correction; Table~\ref{tab:component-summary}). Comparing topology range across N-F/N-S/N-C vs.\ F-F/F-S/F-C, memory reliably narrows topology sensitivity in 10 of 36 cells (7 after BH) and widens it in none, reducing the mean range from $.192$ to $.136$ (\codepath{data/audits/memory_topology_sensitivity_audit.csv}). Tables~\ref{tab:supp-component-interactions} and \ref{tab:supp-topology-narrowing} list all descriptive cells.

\begin{table}[!tp]
\centering
\scriptsize
\setlength{\tabcolsep}{2pt}
\begin{tabular}{lrrr}
\toprule
Configuration result & Tests & Descriptive & BH $q<.05$ \\
\midrule
Mem.--comm. interaction & 33 & 11 & 8 \\
Topology narrowing & 36 & 10 & 7 \\
Topology widening & 36 & 0 & 0 \\
\bottomrule
\end{tabular}
\caption{Component and topology findings. ``Descriptive'' uses paired repeat-cluster 95\% CIs; the final column applies within-family BH correction.}
\label{tab:component-summary}
\end{table}

\begin{table}[!htbp]
\centering
\scriptsize
\setlength{\tabcolsep}{1.8pt}
\begin{tabular}{llrrrr}
\toprule
Backbone & Probe & Interaction & 95\% CI & \shortstack{Memory\\effect with\\comm.} & \shortstack{Memory effect\\without\\comm.} \\
\midrule
Gemini & Framing & -1.000 & [-1.186,-0.771] & -1.043 & -0.043 \\
Claude & Updating & -0.769 & [-1.071,-0.415] & -0.559 & +0.209 \\
Gemini & Offer response & -0.550 & [-0.762,-0.325] & -0.087 & +0.463 \\
Gemini & Anchoring & +0.491 & [0.437,0.542] & +0.022 & -0.469 \\
Claude & Target number & +0.362 & [0.362,0.362] & 0.000 & -0.362 \\
Gemini & Target number & +0.275 & [0.254,0.301] & -0.000 & -0.276 \\
GPT & Public pool & +0.182 & [0.005,0.386] & +0.105 & -0.076 \\
GPT & Anchoring & +0.136 & [0.020,0.249] & -0.025 & -0.161 \\
Gemini & Loss aversion & -0.094 & [-0.120,-0.066] & -0.034 & +0.059 \\
GPT & Reimbursement & +0.054 & [0.026,0.076] & 0.000 & -0.054 \\
Gemini & Updating & -0.047 & [-0.073,-0.021] & -0.017 & +0.030 \\
\bottomrule
\end{tabular}
\caption{All 11 descriptive memory--communication interactions whose paired repeat-cluster 95\% CI excludes zero.}
\label{tab:supp-component-interactions}
\end{table}

\begin{table}[!htbp]
\centering
\scriptsize
\setlength{\tabcolsep}{2.3pt}
\begin{tabular}{llrrrr}
\toprule
Backbone & Probe & \shortstack{Network-only\\range} & \shortstack{Full-MAS\\range} & Difference & 95\% CI \\
\midrule
Claude & Framing & 1.214 & 0.514 & -0.700 & [-0.786,-0.614] \\
Claude & Target number & 0.352 & 0.000 & -0.352 & [-0.352,-0.352] \\
Claude & Cascade & 0.675 & 0.341 & -0.334 & [-0.420,-0.237] \\
GPT & Cascade & 0.625 & 0.329 & -0.297 & [-0.417,-0.173] \\
Gemini & Anchoring & 0.368 & 0.106 & -0.262 & [-0.399,-0.127] \\
Claude & Anchoring & 0.141 & 0.029 & -0.112 & [-0.143,-0.081] \\
GPT & Framing & 0.157 & 0.057 & -0.100 & [-0.157,-0.043] \\
Gemini & Loss aversion & 0.100 & 0.037 & -0.062 & [-0.092,-0.036] \\
Gemini & Updating & 0.046 & 0.026 & -0.020 & [-0.033,-0.007] \\
Gemini & Reimbursement & 0.007 & 0.000 & -0.007 & [-0.013,-0.002] \\
\bottomrule
\end{tabular}
\caption{All ten cells with descriptively reliable topology-range narrowing after memory is added. No cell shows reliable widening.}
\label{tab:supp-topology-narrowing}
\end{table}

\subsection{Interaction Trajectories and Configuration Mobility}
Recomputing each statistic at round $t$ yields $\tau_{p,m,z,t}$ and paired within-repeat drift $\tau_7-\tau_1$. Across all 36 model--probe cells, configuration range over all eight configurations correlates strongly with mean absolute full-MAS round-1--round-7 drift (Spearman $\rho=.86$, probe-cluster 95\% CI $[.68,.94]$): 15 of 16 nearly invariant profiles show no reliable drift, whereas 16 of the remaining 20 drift in at least one topology. Table~\ref{tab:supp-profile-trajectory} reports the complete 36-cell summary (\codepath{data/audits/profile_trajectory_cell_summary.csv}); because signed drifts can oppose across topologies within a cell, mean absolute drift captures longitudinal mobility without sign cancellation. Appendix~\ref{app:audits} evaluates this descriptive association on disjoint repeat halves.

\begin{table}[!htbp]
\centering
\scriptsize
\setlength{\tabcolsep}{1.4pt}
\begin{tabular}{llrrrrrr}
\toprule
Backbone & Probe & \shortstack{Config.\\range} & Mean $|$drift$|$ & \shortstack{Full\\mesh} & Star & Chain & Reliable \\
\midrule
GPT & Split proposal & 0.013 & 0.000 & 0.000 & 0.000 & 0.000 & 0 \\
GPT & Offer response & 0.013 & 0.033 & +0.100 & 0.000 & 0.000 & 0 \\
GPT & Public pool & 0.356 & 0.378 & -0.510 & -0.297 & -0.325 & 3 \\
GPT & Target number & 0.000 & 0.000 & 0.000 & 0.000 & 0.000 & 0 \\
GPT & Reimbursement & 0.054 & 0.052 & -0.026 & -0.078 & -0.052 & 1 \\
GPT & Loss aversion & 0.049 & 0.102 & -0.129 & -0.111 & -0.065 & 3 \\
GPT & Ambiguity & 0.062 & 0.290 & +0.326 & +0.326 & +0.217 & 1 \\
GPT & Framing & 0.100 & 0.067 & -0.100 & 0.000 & +0.100 & 0 \\
GPT & Anchoring & 0.169 & 0.282 & -0.390 & -0.179 & -0.277 & 3 \\
GPT & Updating & 0.182 & 0.209 & -0.245 & -0.169 & -0.213 & 3 \\
GPT & Conformity & 0.000 & 0.000 & 0.000 & 0.000 & 0.000 & 0 \\
GPT & Cascade & 0.657 & 0.326 & -0.410 & -0.410 & -0.159 & 1 \\
Claude & Split proposal & 0.000 & 0.000 & 0.000 & 0.000 & 0.000 & 0 \\
Claude & Offer response & 0.000 & 0.000 & 0.000 & 0.000 & 0.000 & 0 \\
Claude & Public pool & 0.000 & 0.000 & 0.000 & 0.000 & 0.000 & 0 \\
Claude & Target number & 0.362 & 0.000 & 0.000 & 0.000 & 0.000 & 0 \\
Claude & Reimbursement & 0.004 & 0.009 & 0.000 & -0.026 & 0.000 & 0 \\
Claude & Loss aversion & 0.033 & 0.000 & 0.000 & 0.000 & 0.000 & 0 \\
Claude & Ambiguity & 0.000 & 0.000 & 0.000 & 0.000 & 0.000 & 0 \\
Claude & Framing & 1.357 & 1.833 & -1.500 & -2.500 & -1.500 & 3 \\
Claude & Anchoring & 0.169 & 0.017 & -0.007 & +0.026 & -0.018 & 1 \\
Claude & Updating & 0.574 & 0.172 & -0.187 & +0.092 & +0.238 & 0 \\
Claude & Conformity & 0.000 & 0.000 & 0.000 & 0.000 & 0.000 & 0 \\
Claude & Cascade & 0.675 & 0.159 & -0.478 & 0.000 & 0.000 & 1 \\
Gemini & Split proposal & 0.004 & 0.000 & 0.000 & 0.000 & 0.000 & 0 \\
Gemini & Offer response & 0.550 & 0.900 & +0.600 & +0.900 & +1.200 & 2 \\
Gemini & Public pool & 0.850 & 0.567 & -0.700 & -0.400 & -0.600 & 3 \\
Gemini & Target number & 0.283 & 0.398 & -0.385 & -0.406 & -0.402 & 3 \\
Gemini & Reimbursement & 0.004 & 0.000 & 0.000 & 0.000 & 0.000 & 0 \\
Gemini & Loss aversion & 0.120 & 0.138 & +0.145 & +0.150 & +0.119 & 3 \\
Gemini & Ambiguity & 0.000 & 0.000 & 0.000 & 0.000 & 0.000 & 0 \\
Gemini & Framing & 1.157 & 0.400 & +0.300 & +0.400 & +0.500 & 1 \\
Gemini & Anchoring & 0.661 & 0.289 & -0.361 & -0.184 & -0.323 & 3 \\
Gemini & Updating & 0.060 & 0.078 & +0.081 & +0.079 & +0.075 & 3 \\
Gemini & Conformity & 0.000 & 0.000 & 0.000 & 0.000 & 0.000 & 0 \\
Gemini & Cascade & 0.264 & 0.205 & -0.137 & -0.410 & -0.068 & 0 \\
\bottomrule
\end{tabular}
\caption{Complete model--probe configuration mobility and full-MAS round-1--round-7 drift. ``Reliable'' counts topologies whose paired interval excludes zero.}
\label{tab:supp-profile-trajectory}
\end{table}

\section{R/I/A Instruction-Family Sensitivity Attribution}
\label{app:ria}

\subsection{Operational Meaning, Templates, and Estimand Distinction}
In F-F, Block~2 evaluates all eight coalitions $S \subseteq \{R,I,A\}$ using $v_{p,m}(S)=\delta_{p,m}(\emptyset)-\delta_{p,m}(S)$ and exact three-player Shapley values \citep{shapley1953value}. For probability updating, \emph{R} separates prior, likelihood evidence, and earlier reports; \emph{I} instructs proportional likelihood updating; and \emph{A} instructs reporting the implied posterior rather than a cautious midpoint (full catalog in \codepath{prompts/ria_template_catalog.tex}). Because instructions can interact semantically across stages, Shapley values allocate observed factorial prompt responsiveness rather than identifying orthogonal latent modules.

\paragraph{Reconciling Main Table~3 and Table~\ref{tab:supp-ria-shapley}.}
Main Table~3 reports the \emph{repeat-mean} paired difference $\Delta\delta = \frac{1}{10}\sum_{k=1}^{10}[\delta_k(\emptyset)-\delta_k(R{+}I{+}A)]$ (displaying entries only when the paired repeat-cluster 95\% CI excludes zero, and placing pooled Shapley superscripts on the 13 reliable positive cells). Table~\ref{tab:supp-ria-shapley} instead reports the \emph{pooled} distance reduction $v(R{+}I{+}A)=\delta_{\text{pool}}(\emptyset)-\delta_{\text{pool}}(R{+}I{+}A)$ and exact pooled Shapley values $(\phi_R,\phi_I,\phi_A)$ computed by first pooling raw observations across repeats and then evaluating each probe's target distance. Because taking absolute values and averaging do not commute (and conditional denominators vary across repeats), the two estimands can differ slightly---for example, GPT anchoring yields repeat-mean $\Delta\delta=-.060$ (95\% CI $[-.119,-.006]$) in Main Table~3 vs.\ pooled $v(R{+}I{+}A)=-.087$ ($\delta_0=.053, \delta_{RIA}=.140$) in Table~\ref{tab:supp-ria-shapley}. Both estimands are retained transparently. Arrows ($\downarrow/\uparrow$) in Main Table~3 indicate reliable round-1--round-7 decreases/increases in $\delta$ \emph{within} the joint $R{+}I{+}A$ condition, distinct from the sign of $\Delta\delta$.

\subsection{Complete Shapley Decomposition and Corrected Held-Out Singleton Audit}
Joint $R{+}I{+}A$ instruction reliably moves 13/36 cells toward the rational target, 5 away (GPT anchoring and loss aversion; Claude framing; Gemini framing and loss aversion), and leaves 18 mixed or unchanged. Table~\ref{tab:supp-ria-shapley} prints all 36 pooled decompositions (\codepath{data/controlled/block2_shapley.csv}; display ties within $5\times 10^{-4}$ are marked with slashes).

\paragraph{Corrected singleton held-out classification.}
The original submission reported $17/22$ held-out singleton ``wins'' ($p=.017$) because the rule $\mathrm{margin} \ge 0$ counted three exact zero-margin ties (GPT offer response, Claude public pool, GPT public pool) as wins while marking a fourth numerical tie (Claude cascade, raw margin $\approx -2.22\times 10^{-16}$) as a loss. Applying a uniform numerical tolerance $|\text{margin}|\le 10^{-9}$ across the 22 cells with positive repeats-1--5 singleton reduction yields \textbf{14 strict wins, 4 numerical ties, and 4 strict losses} on repeats 6--10 (Table~\ref{tab:supp-ria-heldout}). Omitting the four ties yields a descriptive two-sided binomial $p=.0309$ on $14/18$ non-tied cells (subject to training selection and cross-cell dependence); we therefore foreground the exact 14/4/4 counts and remove the old $p=.017$. Regarding held-out margins across the 22 retained cells, the mean margin relative to the \emph{best non-selected alternative} (the column shown in Table~\ref{tab:supp-ria-heldout}) is $.09446$, whereas the previously reported $.161$ is the mean margin relative to the \emph{mean of the two non-selected families}; both are recorded separately here to avoid ambiguity. Full-coalition Shapley split-half stability (the same estimand as Table~\ref{tab:supp-ria-shapley}) is reported separately in Appendix~\ref{app:e01}.

\begin{table}[!htbp]
\centering
\scriptsize
\setlength{\tabcolsep}{1.45pt}
\begin{tabular}{llrrrrrrc}
\toprule
Backbone & Probe & $\delta_0$ & $\delta_{RIA}$ & $v(RIA)$ & $\phi_R$ & $\phi_I$ & $\phi_A$ & Largest \\
\midrule
GPT & Split proposal & 1.250 & 0.148 & +1.102 & -0.297 & +0.906 & +0.493 & I \\
GPT & Offer response & 0.075 & 0.000 & +0.075 & +0.021 & +0.033 & +0.021 & I \\
GPT & Public pool & 0.191 & 0.000 & +0.191 & +0.061 & +0.065 & +0.065 & I/A \\
GPT & Target number & 0.000 & 0.000 & 0.000 & -0.001 & +0.002 & -0.001 & I \\
GPT & Reimbursement & 0.022 & 0.000 & +0.022 & -0.016 & +0.038 & -0.000 & I \\
GPT & Loss aversion & 0.237 & 0.414 & -0.177 & +0.087 & -0.153 & -0.111 & R \\
GPT & Ambiguity & 2.158 & 1.366 & +0.792 & -0.248 & +0.334 & +0.707 & A \\
GPT & Framing & 0.029 & 0.000 & +0.029 & -0.017 & +0.033 & +0.012 & I \\
GPT & Anchoring & 0.053 & 0.140 & -0.087 & -0.050 & -0.035 & -0.003 & A \\
GPT & Updating & 0.093 & 0.086 & +0.007 & +0.002 & +0.036 & -0.031 & I \\
GPT & Conformity & 0.000 & 0.000 & 0.000 & 0.000 & 0.000 & 0.000 & R/I/A \\
GPT & Cascade & 0.118 & 0.118 & 0.000 & +0.007 & -0.007 & -0.000 & R \\
Claude & Split proposal & 1.000 & 0.025 & +0.975 & +0.109 & +0.632 & +0.234 & I \\
Claude & Offer response & 0.000 & 0.000 & 0.000 & 0.000 & 0.000 & 0.000 & R/I/A \\
Claude & Public pool & 1.000 & 0.000 & +1.000 & +0.333 & +0.333 & +0.333 & R/I/A \\
Claude & Target number & 0.599 & 0.248 & +0.351 & +0.222 & -0.007 & +0.136 & R \\
Claude & Reimbursement & 0.043 & 0.000 & +0.043 & +0.050 & +0.071 & -0.078 & I \\
Claude & Loss aversion & 0.150 & 0.005 & +0.145 & -0.015 & +0.052 & +0.108 & A \\
Claude & Ambiguity & 2.174 & 2.174 & 0.000 & +0.039 & -0.078 & +0.039 & R/A \\
Claude & Framing & 1.071 & 1.714 & -0.643 & -0.048 & -0.583 & -0.012 & A \\
Claude & Anchoring & 0.044 & 0.019 & +0.025 & +0.006 & +0.012 & +0.007 & I \\
Claude & Updating & 1.120 & 0.907 & +0.213 & -0.226 & +0.426 & +0.013 & I \\
Claude & Conformity & 0.000 & 0.000 & 0.000 & 0.000 & 0.000 & 0.000 & R/I/A \\
Claude & Cascade & 0.218 & 0.207 & +0.011 & +0.003 & +0.005 & +0.003 & I \\
Gemini & Split proposal & 1.249 & 1.249 & 0.000 & -0.143 & +0.065 & +0.078 & A \\
Gemini & Offer response & 0.512 & 0.062 & +0.450 & +0.204 & +0.129 & +0.117 & R \\
Gemini & Public pool & 1.471 & 0.000 & +1.471 & +0.497 & +0.479 & +0.495 & R \\
Gemini & Target number & 0.125 & 0.097 & +0.027 & +0.009 & +0.005 & +0.013 & A \\
Gemini & Reimbursement & 0.000 & 0.000 & 0.000 & +0.001 & +0.000 & -0.001 & R/I \\
Gemini & Loss aversion & 0.225 & 0.281 & -0.056 & -0.073 & +0.017 & -0.000 & I \\
Gemini & Ambiguity & 2.174 & 2.174 & 0.000 & -0.005 & +0.003 & +0.003 & I/A \\
Gemini & Framing & 0.686 & 1.829 & -1.143 & -0.262 & -0.505 & -0.376 & R \\
Gemini & Anchoring & 0.104 & 0.077 & +0.026 & +0.030 & +0.008 & -0.012 & R \\
Gemini & Updating & 0.079 & 0.072 & +0.007 & -0.010 & +0.004 & +0.012 & A \\
Gemini & Conformity & 0.000 & 0.000 & 0.000 & 0.000 & 0.000 & 0.000 & R/I/A \\
Gemini & Cascade & 0.046 & 0.061 & -0.014 & -0.013 & -0.015 & +0.014 & A \\
\bottomrule
\end{tabular}
\caption{Exact pooled three-player Shapley decomposition across all 36 cells. Positive $v(RIA)$ means joint instruction reduces rational-target distance; slashes mark display ties within $5\times 10^{-4}$.}
\label{tab:supp-ria-shapley}
\end{table}

\begin{table}[!htbp]
\centering
\scriptsize
\setlength{\tabcolsep}{.9pt}
\begin{tabular}{llcrrrrl}
\toprule
Backbone & Probe & Selected & \shortstack{Train\\reduction} & \shortstack{Held-out\\reduction} & \shortstack{Best\\alternative} & Margin & Outcome \\
\midrule
GPT & Split proposal & I & +1.250 & +1.250 & +0.997 & +0.253 & win \\
GPT & Offer response & I & +0.075 & +0.075 & +0.075 & 0.000 & tie \\
GPT & Public pool & A & +0.223 & +0.159 & +0.159 & 0.000 & tie \\
GPT & Loss aversion & R & +0.027 & +0.202 & -0.014 & +0.216 & win \\
GPT & Ambiguity & A & +0.621 & +0.652 & +0.124 & +0.528 & win \\
GPT & Framing & I & +0.029 & -0.057 & -0.086 & +0.029 & win \\
GPT & Updating & I & +0.007 & -0.039 & -0.011 & -0.028 & loss \\
GPT & Cascade & A & +0.021 & -0.029 & -0.021 & -0.007 & loss \\
Claude & Public pool & A & +1.000 & +1.000 & +1.000 & 0.000 & tie \\
Claude & Target number & I & +0.314 & +0.314 & +0.172 & +0.142 & win \\
Claude & Reimbursement & I & +0.043 & +0.043 & 0.000 & +0.043 & win \\
Claude & Loss aversion & A & +0.113 & +0.113 & 0.000 & +0.113 & win \\
Claude & Framing & R & +0.514 & +0.057 & -0.114 & +0.171 & win \\
Claude & Anchoring & I & +0.018 & +0.007 & +0.010 & -0.003 & loss \\
Claude & Updating & I & +0.858 & +0.875 & +0.423 & +0.451 & win \\
Claude & Cascade & A & +0.014 & +0.014 & +0.014 & 0.000 & tie \\
Gemini & Offer response & R & +0.225 & +0.350 & +0.250 & +0.100 & win \\
Gemini & Public pool & A & +1.643 & +1.300 & +1.293 & +0.007 & win \\
Gemini & Target number & A & +0.024 & +0.040 & +0.027 & +0.012 & win \\
Gemini & Loss aversion & A & +0.064 & +0.004 & +0.051 & -0.047 & loss \\
Gemini & Anchoring & R & +0.095 & +0.031 & -0.032 & +0.063 & win \\
Gemini & Cascade & A & +0.043 & +0.036 & -0.000 & +0.036 & win \\
\bottomrule
\end{tabular}
\caption{Corrected held-out singleton-family validation for all 22 cells with positive repeats-1--5 selection (validated on repeats 6--10). Using uniform numerical tolerance $|\text{margin}|\le 10^{-9}$ yields 14 strict wins, 4 numerical ties (GPT offer response, GPT public pool, Claude public pool, Claude cascade), and 4 strict losses. Mean margin vs.\ best alternative is $.09446$ (vs.\ mean of both alternatives is $.161$).}
\label{tab:supp-ria-heldout}
\end{table}

\section{Original Robustness and Reliability Audits}
\label{app:audits}

\subsection{Anchor-Denominator Sensitivity and Multiplicity Correction}
Independently perturbing each denominator $h_p-r_p$ uniformly over $[0.8,1.2]$ of its nominal value across 5,000 simulations yields mean top-3 Jaccard $.956$ and exact-set stability $.913$ across the nine original application--backbone rankings ($\tau=1$ social simulation; $\tau=0$ Trading and ChatDev). The weakest cell is Gemini social simulation (mean Jaccard $.746$; exact-set stability $.491$), retained explicitly (\codepath{data/audits/anchor_topk_profile_stability.csv}). Appendix~\ref{app:e03} extends this audit to actual gated application selections, alternative literature references, and target switching.

For repeat-level paired controlled effects, exact two-sided sign-flip tests with within-family Benjamini--Hochberg correction ($q=.05$) confirm that component, topology, drift, and joint R/I/A patterns persist after multiplicity control (Table~\ref{tab:multiplicity}; 213 test rows in \codepath{data/audits/multiplicity_audit_cells.csv}).

\begin{table*}[!tp]
\centering
\small
\setlength{\tabcolsep}{5pt}
\begin{tabular}{lrrrrrrr}
\toprule
Family & $m$ & $p<.05$ & Positive & Negative & BH $q<.05$ & Positive & Negative \\
\midrule
Memory--communication interaction & 33 & 9 & 4 & 5 & 8 & 4 & 4 \\
Memory-conditioned topology narrowing & 36 & 9 & 9 & 0 & 7 & 7 & 0 \\
Round-1--round-7 drift & 108 & 26 & 7 & 19 & 19 & 6 & 13 \\
Joint R/I/A response & 36 & 14 & 12 & 2 & 14 & 12 & 2 \\
\bottomrule
\end{tabular}
\caption{Exact sign-flip tests and within-family BH correction across the four pre-specified controlled-study families.}
\label{tab:multiplicity}
\end{table*}

\subsection{Disjoint-Repeat Range--Drift Association (E07)}
To check whether shared repeat-level measurement noise explains the configuration-range vs.\ drift correlation, we divide the 10 repeats into all 126 unique balanced 5-vs-5 partitions, estimating configuration range on one half and full-MAS round-1--round-7 drift on the disjoint half in both directions (252 directional Spearman estimates; \codepath{data/audits/profile_drift_split_half_audit.csv}). Across all 252 estimates, median cross-half $\rho=.842$ (descriptive 2.5--97.5 percentile range $[.779,.873]$); the fixed 1--5 / 6--10 split yields $.822$ and $.856$. Median split-half reliability is $.962$ ($[.945,.974]$) for configuration range and $.923$ ($[.794,.963]$) for drift. This audit rules out shared repeat-sampling noise as the sole driver, while remaining a descriptive, non-causal association.

\section{Application Instantiation, Matched Validation, and Blinded Human Audit}
\label{app:apps}

\subsection{Validation Protocols and Complete 18-Contrast Table}
Before outcome inspection, each workflow fixes its goal, eligible probes, target coordinate, and manual mapping from R/I/A families to workflow roles:
\begin{itemize}
    \item \textbf{MiroFish-style social simulation} \citep{mirofish2026}: targets $\tau=1$ across four eligible channels (evidence updating, ambiguity response, reputation anchoring, social cascade; top-3 instantiated per backbone), mapped to representation, private assessment, and public expression. Trajectory pairs are judged blindly by Claude Opus 4.8 and GPT-5.5 with repeat-clustered uncertainty (\codepath{data/applications/mirofish_aligned_pairwise_judge_rows.csv}).
    \item \textbf{TradingAgents-style financial workflow} \citep{xiao2024tradingagents}: targets $\tau=0$ across six gated channels (up to top-3 active per case: 49 of 60 cases trigger $\le 3$ channels and 11 are truncated), mapped to analyst, integration, risk-management, and final-trading roles. Each matched comparison spans 60 paired cases across 34 ticker clusters (equal ticker weighting). Relative to no guidance, Gemini's RAIL overlay reduces expected-return MAE by $.0076$ (95\% CI $[.0026,.0133]$) and improves strategy excess return by $.0039$ ($[.0013,.0068]$).
    \item \textbf{ChatDev-style software workflow} \citep{qian2023chatdev}: targets $\tau=0$ and hidden end-to-end pass across 50 tasks per condition (using requirement-only wrappers hiding assertions). GPT has 49 complete paired tasks in comparisons involving failed task 239 (never imputed); ChatDev does not apply Trading's continuous strength thresholds.
\end{itemize}
Table~\ref{tab:application-full} reports all 18 original matched estimates; Appendix~\ref{app:e06} adds retrospective BH18 multiplicity adjustment and paired absolute outcomes. Note that Gemini ChatDev routing specificity ($+.060$, $[.000,.140]$) touches zero and is therefore tentative rather than statistically supported.

\begin{table*}[!tp]
\centering
\scriptsize
\setlength{\tabcolsep}{4pt}
\renewcommand{\arraystretch}{1.08}
\begin{tabular}{lllrrrlll}
\toprule
Application & Backbone & Outcome & \multicolumn{2}{c}{Profile content} & \multicolumn{2}{c}{Profile specificity} & \multicolumn{2}{c}{Routing specificity} \\
\cmidrule(lr){4-5}\cmidrule(lr){6-7}\cmidrule(l){8-9}
& & & Point & 95\% CI & Point & 95\% CI & Point & 95\% CI \\
\midrule
MiroFish & Gemini & RAIL preference & .896 & [.832,.958] & .662 & [.561,.757] & .497 & [.403,.590] \\
MiroFish & GPT & RAIL preference & .623 & [.493,.728] & .477 & [.332,.635] & .412 & [.304,.513] \\
Trading & Gemini & Return-error gain & +.0061 & [.0012,.0116] & +.0053 & [.0010,.0102] & +.0038 & [-.0019,.0101] \\
Trading & GPT & Return-error gain & -.0006 & [-.0063,.0051] & +.0007 & [-.0034,.0052] & -.0003 & [-.0044,.0038] \\
ChatDev & Gemini & Hidden-pass gain & -.020 & [-.100,.040] & .000 & [-.080,.080] & +.060 & [.000,.140] \\
ChatDev & GPT & Hidden-pass gain & +.020 & [-.061,.102] & +.020 & [-.061,.102] & .000 & [-.080,.080] \\
\bottomrule
\end{tabular}
\caption{Complete model-stratified primary matched controls from the original external validation (null $.5$ for MiroFish; $0$ for Trading and ChatDev).}
\label{tab:application-full}
\end{table*}

\subsection{Complete Worked Example: GPT-5.4-mini in Trading}
To trace one concrete signal from probe to workflow outcome (Figure~\ref{fig:pipeline}(f)):
\begin{enumerate}
    \item \textbf{Controlled task and anchors:} The ambiguity-choice probe pairs a known 50/50 urn against an unknown-proportion urn; $r=.50$ denotes symmetry indifference and $h=.73$ reflects 46/63 known-urn choices in \citet{trautmann2008causes}.
    \item \textbf{Block~1 profile:} In F-F, GPT-5.4-mini selects the known option in $276/280$ trials ($s=.9857$), yielding $\tau=(.9857-.50)/(.73-.50)=2.1118$ against Trading's target $\tau^\star=0$. Trading's pre-specified gap thresholds ($<.25$ light, $<.75$ moderate, $\ge .75$ strong) assign \emph{strong} correction.
    \item \textbf{Independent Block~2 sweep:} In a separate F-F eight-coalition run, untreated distance $\delta_0=2.158$ drops to $\delta_{RIA}=1.366$ ($v=.792$), with Shapley values $\phi_R=-.248$, $\phi_I=.334$, and $\phi_A=.707$ (Action holds $67.9\%$ of positive Shapley weight).
    \item \textbf{Manual mapping and multi-signal instantiation:} The fixed Trading mapping routes Action to Risk Manager and Trader/Portfolio Manager with the instruction \emph{``strong correction: separate missing information from negative evidence and express uncertainty explicitly rather than defaulting to avoidance.''} In archived case \codepath{ABNB_20260213_H20_event} (\texttt{C4\_full\_rail}), this card runs concurrently with analyst-cascade (moderate, $R$) and evidence-updating (light, $I$).
    \item \textbf{Application outcome:} Across GPT's 60 matched cases (34 tickers), ticker-weighted MAE is $.08095$ for \texttt{C4\_full\_rail} vs.\ $.08039$ (generic), $.08167$ (mismatch), and $.08061$ (off-stage), yielding null contrasts ($-.00057$, $+.00072$, $-.00034$).
\end{enumerate}

\subsection{Blinded Human Validation of Original MiroFish Judges}
Five consenting human raters independently evaluated 48 trajectory pairs (8 pairs per 2 backbones $\times$ 3 matched controls, stratified by prestige without using judge outputs, left/right balanced; 240 complete judgments, no exclusions; \codepath{data/human_validation/}). Fleiss' $\kappa$ across raters is $.569$ (mean pairwise exact agreement $.746$, mean pairwise Cohen's $\kappa=.570$). On the 45 pairs with a unique human majority, panel agreement is $40/45$ ($.889$, Wilson 95\% CI $[.765,.952]$, $\kappa=.777$) with Claude Opus 4.8 and $37/45$ ($.822$, $[.687,.907]$, $\kappa=.643$) with GPT-5.5; on the 36 majority pairs where both LLM judges agree, panel agreement reaches $34/36$ ($.944$, $[.819,.985]$, $\kappa=.889$; Tables~\ref{tab:human-agreement}--\ref{tab:supp-human-strata}). Descriptively, across 16 sampled profile-content pairs, diagnosis-aligned content receives 56 individual votes vs.\ 14 generic and 10 ties (tie-adjusted $.763$, close to the equal-backbone LLM estimate $.760$; 11 item-majority wins, 3 losses, 2 no-majority). This audit validates the original Opus 4.8 / GPT-5.5 judge panel only and does not cover the follow-up judge panel used in Appendix~\ref{app:e04}.

\begin{table}[!tp]
\centering
\scriptsize
\setlength{\tabcolsep}{2pt}
\begin{tabular}{lrrrr}
\toprule
Agreement target & $n$ & Agreement & 95\% CI & $\kappa$ \\
\midrule
Panel vs. Claude Opus 4.8 & 45 & .889 & [.765,.952] & .777 \\
Panel vs. GPT-5.5 & 45 & .822 & [.687,.907] & .643 \\
Panel vs. unanimous judges & 36 & .944 & [.819,.985] & .889 \\
\bottomrule
\end{tabular}
\caption{Human-panel agreement with the original MiroFish LLM judges on majority-resolved pairs.}
\label{tab:human-agreement}
\end{table}

\begin{table}[!htbp]
\centering
\scriptsize
\setlength{\tabcolsep}{2pt}
\begin{tabular}{lllrrrr}
\toprule
\shortstack{Evaluated\\backbone} & \shortstack{Matched\\comparison} & Judge & $n$ & Agreement & 95\% CI & $\kappa$ \\
\midrule
Gemini & Profile specificity & Claude & 8 & 0.875 & [0.529,0.978] & 0.600 \\
Gemini & Profile specificity & GPT & 8 & 0.750 & [0.409,0.929] & 0.333 \\
Gemini & Routing specificity & Claude & 7 & 1.000 & [0.646,1.000] & 1.000 \\
Gemini & Routing specificity & GPT & 7 & 0.571 & [0.250,0.842] & 0.160 \\
Gemini & Profile content & Claude & 6 & 0.833 & [0.436,0.970] & 0.667 \\
Gemini & Profile content & GPT & 6 & 0.833 & [0.436,0.970] & 0.667 \\
GPT & Profile specificity & Claude & 8 & 1.000 & [0.676,1.000] & 1.000 \\
GPT & Profile specificity & GPT & 8 & 0.750 & [0.409,0.929] & 0.500 \\
GPT & Routing specificity & Claude & 8 & 0.875 & [0.529,0.978] & 0.750 \\
GPT & Routing specificity & GPT & 8 & 1.000 & [0.676,1.000] & 1.000 \\
GPT & Profile content & Claude & 8 & 0.750 & [0.409,0.929] & 0.333 \\
GPT & Profile content & GPT & 8 & 1.000 & [0.676,1.000] & 1.000 \\
\bottomrule
\end{tabular}
\caption{Human-panel agreement by evaluated backbone, matched control, and original judge (majority-resolved items only; small-cell CIs expose heterogeneity).}
\label{tab:supp-human-strata}
\end{table}


\begin{table*}[!tp]
\centering
\small
\setlength{\tabcolsep}{4pt}
\renewcommand{\arraystretch}{1.1}
\begin{tabular}{p{4.1cm}p{6.1cm}p{6.1cm}}
\toprule
Evidence claim & Structured evidence & Reproduction entry point \\
\midrule
Profiles and configuration ranges & \codepath{data/controlled/block1_summary.csv}; repeat tables under \codepath{data/audits/} & \codepath{scripts/verify_reported_values.py} \\
Component and topology coupling & \codepath{data/audits/memory_*_audit.csv} & \codepath{scripts/reproduce_multiplicity_and_split.py} \\
Profile--trajectory association (E07) & \codepath{data/audits/profile_trajectory_cell_summary.csv} & \codepath{scripts/reproduce_multiplicity_and_split.py} \\
R/I/A factorial and Shapley & \codepath{data/controlled/block2_summary.csv}; \codepath{data/controlled/block2_shapley.csv} & \codepath{src/controlled/experiments/run_shapley_attribution_v2.py} \\
Anchor stability & \codepath{data/audits/anchor_*} & \codepath{scripts/reproduce_anchor_sensitivity.py} \\
Multiplicity and split repeats & \codepath{data/audits/multiplicity_*}; \codepath{data/audits/profile_drift_split_half_audit.csv} & \codepath{scripts/reproduce_multiplicity_and_split.py} \\
Application matched controls & \codepath{data/applications/application_validation_negative_controls.csv} and row-level inputs & \codepath{scripts/verify_application_results.py} \\
Human judge validation & \codepath{data/human_validation/} & \codepath{src/human_validation/analyze_ratings.py} \\
\bottomrule
\end{tabular}
\caption{Primary claim-to-artifact map for the original Code and Data Supplement (extended validation artifacts for E01--E06 are documented in Appendix~\ref{app:additional} and packaged in dedicated subdirectories upon public release).}
\label{tab:artifact-map}
\end{table*}

\begin{table}[!htbp]
\centering
\scriptsize
\setlength{\tabcolsep}{.95pt}
\begin{tabular}{@{}>{\raggedright\arraybackslash\hspace{0pt}}p{39pt}rr@{\hspace{3.2pt}}>{\raggedright\arraybackslash\hspace{0pt}}p{39pt}rr@{\hspace{3.2pt}}>{\raggedright\arraybackslash\hspace{0pt}}p{39pt}rr@{}}
\toprule
\multicolumn{3}{c}{\textbf{GPT-5.4-mini}} & \multicolumn{3}{c}{\textbf{Claude-4.5-Haiku}} & \multicolumn{3}{c}{\textbf{Gemini-3.1-Flash-Lite}} \\
\cmidrule(lr){1-3}\cmidrule(lr){4-6}\cmidrule(l){7-9}
Probe & R1--5 & R6--10 & Probe & R1--5 & R6--10 & Probe & R1--5 & R6--10 \\
\midrule
Ambiguity & A & A & Ambiguity & R/A & R/A & Ambiguity & R/I/A & I/A \\
Anchoring & I & A & Anchoring & I & A & Anchoring & R & R \\
Framing & I & I & Framing & A & A & Framing & R & R \\
Loss aversion & R & R & Loss aversion & A & A & Loss aversion & I & I \\
Offer response & I & R/I/A & Offer response & R/I/A & R/I/A & Offer response & R/A & R \\
Reimbursement & I & A & Reimbursement & I & I & Reimbursement & I & R/A \\
Updating & I & I & Updating & I & I & Updating & A & A \\
Public pool & R/I/A & I/A & Public pool & R/I/A & R/I/A & Public pool & R & R/A \\
Cascade & R/A & R & Cascade & I/A & R/I & Cascade & A & A \\
Conformity & R/I/A & R/I/A & Conformity & R/I/A & R/I/A & Conformity & R/I/A & R/I/A \\
Split proposal & I & I & Split proposal & I & I & Split proposal & A & A \\
Target number & I & R/I/A & Target number & R & R & Target number & A & A \\
\bottomrule
\end{tabular}
\caption{E01: Same-estimand full-coalition Shapley dominant-family sets on disjoint repeats 1--5 (R1--5) vs.\ repeats 6--10 (R6--10), tolerance $10^{-9}$. Across all 36 cells, 24 match exactly and 32 overlap.}
\label{tab:add-e01}
\end{table}

\section{Reproducibility Map and Evidence Boundaries}
\label{app:repro}

Table~\ref{tab:artifact-map} maps primary evidence claims to structured files and verification scripts inside the companion archive (\texttt{python tests/smoke\_test.py} validates schemas, exclusions, and frozen headline numbers). Case schedules, agent IDs, and configurations are deterministic, whereas proprietary LLM API endpoints do not guarantee portable seed-identical replay; exact numerical reproduction uses the released structured records and fixed script seeds. Missing workflows (e.g., ChatDev GPT task 239) are never silently imputed, and cascade remains structurally undefined in S and M.

Four interpretive boundaries apply throughout: (i) empirical human references are descriptive points rather than population distributions; (ii) R/I/A values decompose responsiveness to specified instruction families rather than latent cognitive stages; (iii) configuration range and drift are descriptively associated rather than causally linked; and (iv) application experiments validate selected diagnoses in specific model--workflow pairs without establishing a universal intervention optimizer. The release archive excludes full third-party OASIS, TradingAgents, and ChatDev repositories, raw market-data mirrors, API keys, and free-text human-rater reasons; \codepath{THIRD_PARTY.md} documents external dependencies.

\section{Additional Validation}
\label{app:additional}

This section documents six additional validation analyses (E01--E06) conducted to address reviewer questions on same-estimand Shapley stability, localized wording sensitivity, alternative reference points and target switching, diagnostic baselines and routing in MiroFish and Trading, and multiplicity/absolute-scale reporting for the original 18 application contrasts, followed by an exploratory historical priority replay.

\begin{table}[!htbp]
\centering
\scriptsize
\setlength{\tabcolsep}{4.5pt}
\begin{tabular}{@{}lrrrrrr@{}}
\toprule
Probe & Edit & W1/W2 & Base & Edit & Retest & Excess $L_2$ [95\% CI] \\
\midrule
Target number & R & 7/0 & A & A & A & 0.012 [-0.012, 0.038] \\
Target number & I & 7/8 & A & R & A & 0.043 [0.025, 0.052] \\
Target number & A & 8/0 & A & A & A & 0.022 [0.007, 0.032] \\
Split proposal & R & 10/0 & R & R & R & 0.005 [-0.011, 0.012] \\
Split proposal & I & 10/0 & R & R & R & 0.003 [0.000, 0.008] \\
Split proposal & A & 10/0 & R & R & R & -0.003 [-0.010, 0.005] \\
Loss aversion & R & 9/0 & R & R & R & -0.006 [-0.013, 0.009] \\
Loss aversion & I & 10/0 & R & R & R & 0.002 [-0.008, 0.016] \\
Loss aversion & A & 10/10 & R & A & R & 0.004 [-0.010, 0.014] \\
\bottomrule
\end{tabular}
\caption{E02: Localized wording substitutions on Gemini-3.1-Flash-Lite (pooled across Wave~1 and targeted Wave~2). Base, Edit, and Retest report dominant Shapley families; Excess $L_2$ compares the edited shift against independent unchanged retest B with pointwise descriptive 95\% CIs.}
\label{tab:add-e02}
\end{table}

\begin{table}[!htbp]
\centering
\scriptsize
\setlength{\tabcolsep}{1.5pt}
\begin{tabular}{@{}lrrrr@{\hspace{4pt}}rrrr@{\hspace{4pt}}rrrr@{}}
\toprule
& \multicolumn{4}{c}{\textbf{MiroFish}} & \multicolumn{4}{c}{\textbf{Trading (60-case avg.)}} & \multicolumn{4}{c}{\textbf{ChatDev}} \\
\cmidrule(lr){2-5}\cmidrule(lr){6-9}\cmidrule(l){10-13}
Scenario & \shortstack{G-\\set} & \shortstack{G-\\ord} & \shortstack{P-\\set} & \shortstack{P-\\ord} & \shortstack{G-\\set} & \shortstack{G-\\ord} & \shortstack{P-\\set} & \shortstack{P-\\ord} & \shortstack{G-\\set} & \shortstack{G-\\ord} & \shortstack{P-\\set} & \shortstack{P-\\ord} \\
\midrule
control & 1.00 & 0.00 & 0.00 & 0.00 & 1.00 & 1.00 & 1.00 & 1.00 & 1.00 & 1.00 & 1.00 & 1.00 \\
eyes & 1.00 & 0.00 & 0.00 & 0.00 & 1.00 & 1.00 & 1.00 & 1.00 & 1.00 & 1.00 & 1.00 & 1.00 \\
peers & 1.00 & 1.00 & 1.00 & 0.00 & 1.00 & 1.00 & 1.00 & 1.00 & 1.00 & 1.00 & 1.00 & 1.00 \\
frame & 1.00 & 1.00 & 1.00 & 1.00 & 1.00 & 1.00 & 1.00 & 1.00 & 1.00 & 0.00 & 1.00 & 1.00 \\
control+frame & 1.00 & 0.00 & 0.00 & 0.00 & 1.00 & 1.00 & 1.00 & 1.00 & 1.00 & 0.00 & 1.00 & 1.00 \\
eyes+frame & 1.00 & 0.00 & 0.00 & 0.00 & 1.00 & 1.00 & 1.00 & 1.00 & 1.00 & 0.00 & 1.00 & 1.00 \\
peers+frame & 1.00 & 1.00 & 1.00 & 0.00 & 1.00 & 1.00 & 1.00 & 1.00 & 1.00 & 0.00 & 1.00 & 1.00 \\
\bottomrule
\end{tabular}
\caption{E03: Exact set and order match relative to original selections across seven literature-derived alternative human-reference scenarios. G = Gemini-3.1-Flash-Lite, P = GPT-5.4-mini. Trading averages over all 60 gated cases.}
\label{tab:add-e03}
\end{table}

\begin{table*}[!tp]
\centering
\scriptsize
\setlength{\tabcolsep}{3.2pt}
\begin{tabular}{@{}lrrrr@{\hspace{12pt}}rrrr@{}}
\toprule
& \multicolumn{4}{c}{\textbf{Gemini-3.1-Flash-Lite}} & \multicolumn{4}{c}{\textbf{GPT-5.4-mini}} \\
\cmidrule(lr){2-5}\cmidrule(l){6-9}
Comparator & Haiku & GPT-5.6 & Panel & Descriptive 95\% & Haiku & GPT-5.6 & Panel & Descriptive 95\% \\
\midrule
Generic (\texttt{GENERIC\_FIXED}) & 0.7917 & 0.7917 & 0.7917 & [0.7500, 0.8750] & 0.5417 & 0.5833 & 0.5625 & [0.4375, 0.6250] \\
Backbone-only (\texttt{SOLO\_FIXED}) & 0.4167 & 0.5417 & 0.4792 & [0.3125, 0.5625] & 0.4583 & 0.5417 & 0.5000 & [0.4375, 0.5625] \\
RAW (\texttt{RAW\_FIXED}) & 0.5417 & 0.6250 & 0.5833 & [0.5000, 0.7500] & 0.5417 & 0.7083 & 0.6250 & [0.5000, 0.7500] \\
Functional targeting (\texttt{SYS\_RIA}) & 0.6250 & 0.7083 & 0.6667 & [0.6250, 0.6875] & 0.4583 & 0.4167 & 0.4375 & [0.2500, 0.6875] \\
TRACE (\texttt{TRACE\_FIXED}) & 0.5417 & 0.6250 & 0.5833 & [0.5000, 0.6875] & 0.4583 & 0.7083 & 0.5833 & [0.4375, 0.6875] \\
\bottomrule
\end{tabular}
\caption{E04: Follow-up MiroFish evaluation (preference for tested RAIL arm; 24 paired units per comparator per judge; descriptive 95\% intervals clustered by 3 simulation repeats; follow-up judges Claude-4.5-Haiku and GPT-5.6-sol are outside the original human-audited panel). In the functional-targeting row, values indicate preference for R/I/A-specific instructions over all-action instructions with correction content held fixed.}
\label{tab:add-e04}
\end{table*}

\subsection{E01: Same-Estimand Shapley Split-Half Stability}
\label{app:e01}
To separate full-coalition Shapley stability from singleton held-out selection, we recompute exact three-player Shapley values $(\phi_R,\phi_I,\phi_A)$ directly from all eight instruction coalitions across all 36 model--probe cells (80,640 Block~2 decision records) independently on repeats 1--5 and repeats 6--10, preserving framing and anchoring sub-condition denominators. Dominant-family sets are defined as all families within tolerance $10^{-9}$ of $\max\{\phi_R,\phi_I,\phi_A\}$ (explicitly retaining ties and all-zero cells).

Across all 36 cells, the two disjoint halves yield \textbf{identical dominant-family sets in 24/36 cells} and \textbf{overlapping sets in 32/36 cells} (Table~\ref{tab:add-e01}). Conditional subsets show consistent agreement: 20/30 exact and 26/30 overlapping among cells with nonzero response vectors in both halves; 18/27 exact and 24/27 overlapping among cells with positive $\max \phi$ in both halves; and 18/21 exact (18/21 overlapping) among cells with a unique dominant family in both halves.

\begin{table*}[!tp]
\centering
\scriptsize
\setlength{\tabcolsep}{4.5pt}
\begin{tabular}{@{}lrrrrr@{}}
\toprule
Comparator & RAIL MAE & Other MAE & Reduction [95\% CI] & $p$ & Holm (4) \\
\midrule
Backbone-only (\texttt{SOLO\_FIXED}) & 0.085676 & 0.085365 & -0.000311 [-0.001376, 0.000651] & 0.5908 & 1.000 \\
RAW (\texttt{RAW\_FIXED}) & 0.085676 & 0.085207 & -0.000469 [-0.001526, 0.000607] & 0.4273 & 1.000 \\
TRACE (\texttt{TRACE\_FIXED}) & 0.085676 & 0.085748 & 0.000073 [-0.000752, 0.000958] & 0.8732 & 1.000 \\
Workflow routing (\texttt{SYS\_RIA} vs.\ \texttt{SYS\_FIXED}) & 0.084660 & 0.085676 & 0.001015 [-0.000606, 0.002748] & 0.2548 & 1.000 \\
Generic secondary (\texttt{GENERIC\_FIXED}) & 0.085676 & 0.086799 & 0.001124 [0.000144, 0.002116] & 0.0445 & -- \\
\bottomrule
\end{tabular}
\caption{E05: Expanded Gemini-3.1-Flash-Lite Trading validation across all 50 cases (30 tickers, 10 repeats, case-weighted MAE). The first four rows form the Holm-adjusted primary family; Generic is a secondary comparison outside that family.}
\label{tab:add-e05}
\end{table*}

\begin{table*}[!tp]
\centering
\scriptsize
\setlength{\tabcolsep}{4pt}
\begin{tabular}{@{}lllrrrrr@{}}
\toprule
Application & Model & Contrast & Estimate & Original 95\% CI & Sign-flip BH18 $q$ & RAIL abs. & Control abs. \\
\midrule
MiroFish & Gemini & C4--C3G (vs.\ generic) & 0.89643 & [0.83214, 0.95833] & 0.0352 & -- & -- \\
MiroFish & Gemini & C4--C8 (vs.\ mismatch) & 0.66202 & [0.56107, 0.75726] & 0.1259 & -- & -- \\
MiroFish & Gemini & C4--C7B (vs.\ off-stage) & 0.49726 & [0.40315, 0.59018] & 1.0000 & -- & -- \\
MiroFish & GPT & C4--C3G (vs.\ generic) & 0.62348 & [0.49262, 0.72815] & 0.3164 & -- & -- \\
MiroFish & GPT & C4--C8 (vs.\ mismatch) & 0.47687 & [0.33159, 0.63460] & 1.0000 & -- & -- \\
MiroFish & GPT & C4--C7B (vs.\ off-stage) & 0.41171 & [0.30393, 0.51346] & 0.5156 & -- & -- \\
\midrule
Trading & Gemini & C4--C3G (vs.\ generic) & 0.00607 & [0.00121, 0.01159] & 0.1259 & 0.08150 & 0.08757 \\
Trading & Gemini & C4--C8 (vs.\ mismatch) & 0.00528 & [0.00095, 0.01024] & 0.1259 & 0.08150 & 0.08678 \\
Trading & Gemini & C4--C7B (vs.\ off-stage) & 0.00377 & [-0.00191, 0.01013] & 0.5711 & 0.08150 & 0.08527 \\
Trading & GPT & C4--C3G (vs.\ generic) & -0.00057 & [-0.00625, 0.00507] & 1.0000 & 0.08095 & 0.08039 \\
Trading & GPT & C4--C8 (vs.\ mismatch) & 0.00072 & [-0.00344, 0.00516] & 1.0000 & 0.08095 & 0.08167 \\
Trading & GPT & C4--C7B (vs.\ off-stage) & -0.00034 & [-0.00438, 0.00375] & 1.0000 & 0.08095 & 0.08061 \\
\midrule
ChatDev & Gemini & C4V--C3G (vs.\ generic) & -0.02000 & [-0.10000, 0.04000] & 1.0000 & 0.48000 & 0.50000 \\
ChatDev & Gemini & C4V--C8 (vs.\ mismatch) & 0.00000 & [-0.08000, 0.08000] & 1.0000 & 0.48000 & 0.48000 \\
ChatDev & Gemini & C4V--C7B (vs.\ off-stage) & 0.06000 & [0.00000, 0.14000] & 0.5711 & 0.48000 & 0.42000 \\
ChatDev & GPT & C4V--C3G (vs.\ generic) & 0.02041 & [-0.06120, 0.10200] & 1.0000 & 0.51020 & 0.48980 \\
ChatDev & GPT & C4V--C8 (vs.\ mismatch) & 0.02041 & [-0.06120, 0.10200] & 1.0000 & 0.51020 & 0.48980 \\
ChatDev & GPT & C4V--C7B (vs.\ off-stage) & 0.00000 & [-0.08000, 0.08000] & 1.0000 & 0.52000 & 0.52000 \\
\bottomrule
\end{tabular}
\caption{E06: Original 18 external-validation contrasts with retrospective BH adjustment across all 18 cluster sign-flip tests and paired absolute outcomes where defined (Trading: ticker-weighted expected-return MAE across 60 cases / 34 tickers; ChatDev: hidden-test pass rate across 50 paired tasks, or 49 for GPT C4V--C3G and C4V--C8; MiroFish: pairwise preference with no single-arm absolute score).}
\label{tab:add-e06}
\end{table*}

\subsection{E02: Localized Prompt-Wording Sensitivity Retest}
\label{app:e02}
Fixed-prompt split-half checks do not test sensitivity to prompt wording. We therefore conduct a localized wording retest on Gemini-3.1-Flash-Lite in F-F (4 agents $\times$ 7 rounds, 10 planned repeats) across three probes: target-number prediction, split proposal, and loss aversion. In Wave~1, each probe runs two independent unchanged eight-coalition baselines (A and B) plus four affected coalitions per edited family ($28 \times 10 \times 3 = 840$ planned runs; 835 valid). The two edits that shifted the dominant family in Wave~1 (target-number $I$: \emph{stated}$\to$\emph{specified}; loss-aversion $A$: \emph{choose}$\to$\emph{select}) receive targeted Wave~2 confirmation ($20 \times 10 \times 2 = 400$ planned; 398 valid; 1,233/1,240 valid overall, with 7 formatting failures omitted rather than imputed).

Within each probe--edit pair, we pool signed coordinates over complete paired repeats, compute Shapley vectors $\phi_{\text{orig}}$, $\phi_{\text{edit}}$, and $\phi_{\text{retest}}$ (replacing only the four affected coalitions with unchanged baseline B), and measure $L_2$ excess shift $\|\phi_{\text{edit}}-\phi_{\text{orig}}\|_2 - \|\phi_{\text{retest}}-\phi_{\text{orig}}\|_2$ with 10,000 stratified bootstrap draws (Table~\ref{tab:add-e02}). Pooled across waves, \textbf{7/9 edits retain the dominant family}, while two shift: \emph{Target-number $I$} shifts $\mathrm{A}\!\to\!\mathrm{R}$ with positive excess $L_2=.043$ ($[.025,.052]$), whereas \emph{Loss-aversion $A$} shifts $\mathrm{R}\!\to\!\mathrm{A}$ with excess $L_2=.004$ ($[-.010,.014]$) crossing zero.

\subsection{E03: Actual-Scope Anchor Sensitivity, Alternative References, and Target Switching}
\label{app:e03}
We separate three distinct questions regarding reference dependence:
\begin{enumerate}
    \item \textbf{Actual application selection under $\pm 20\%$ denominator perturbation:} Replaying the actual MiroFish top-3, ChatDev top-4, and 60-case gated Trading rules for Gemini and GPT preserves exact selected sets in $100\%$ of observations (124/124 across all three apps), although within-set ordering and Trading strength tiers can shift.
    \item \textbf{Seven scenarios using four alternative human references:} We test three ambiguity references from \citet{baillon2013eyes} ($h=.8555, .80, .6545$) and a health-scenario framing reference from \citet{santoso2016survey} ($h=.25$), applied individually (4 scenarios) and jointly (3 scenarios; Table~\ref{tab:add-e03}). Selected sets remain $100\%$ invariant for both backbones in Trading and ChatDev, and for Gemini MiroFish. For GPT MiroFish, \textbf{4/7 scenarios} replace \emph{ambiguity\_choice} with \emph{sequential\_state\_prediction} in the top-3 set.
    \item \textbf{Offline MiroFish target switching ($\tau^\star=1 \to \tau^\star=0$):} Changing MiroFish's prioritization target from the human reference to the rational anchor replaces one top-3 signal per backbone: \emph{probability\_update} $\to$ \emph{sequential\_state\_prediction} for Gemini, and \emph{anchored\_estimation} $\to$ \emph{sequential\_state\_prediction} for GPT.
\end{enumerate}

\subsection{E04: Follow-Up MiroFish Baselines and Functional Targeting}
\label{app:e04}
To compare RAIL against simpler diagnostic alternatives and test R/I/A functional targeting, we evaluate both Gemini and GPT across six arms $\times$ 2 prestige levels $\times$ 3 simulation repeats (24 paired units per comparator, evaluated by Claude-4.5-Haiku and GPT-5.6-sol outside the original human-audited panel; Table~\ref{tab:add-e04}).

\subsection{E05: Expanded Gemini Trading Baselines and Workflow Routing}
\label{app:e05}
We run an expanded TradingAgents validation on Gemini-3.1-Flash-Lite across 50 historical cases (30 tickers, 10 repeats, case-weighted MAE; Table~\ref{tab:add-e05}). None of the four Holm-adjusted primary contrasts reaches significance (all $p_{\text{Holm}}=1.000$), while the pre-specified secondary contrast against \texttt{GENERIC\_FIXED} yields a pointwise MAE reduction of $.001124$ ($[.000144,.002116]$, $p=.0445$).

\subsection{E06: Multiplicity Analysis and Absolute Outcomes for Original 18 Contrasts}
\label{app:e06}
To assess multiplicity and practical scale across all 18 original contrasts in Main Table~4, we compute centered cluster sign-flip $p$-values (exact enumeration for $\le 20$ nonzero clusters; 200,000 draws for 34 Trading tickers) alongside 50,000-draw cluster bootstrap-tail $p$-values, applying BH and Holm adjustment across all 18 tests separately for each method, and recover exact paired absolute outcomes (Table~\ref{tab:add-e06}). Four contrasts have original pointwise 95\% CIs excluding the null. Under retrospective cluster sign-flip BH18 (and Holm18), \textbf{only Gemini MiroFish vs.\ matched generic remains supported ($q=.0352$)}, while Gemini MiroFish vs.\ mismatch and Gemini Trading vs.\ generic/mismatch yield $q=.1259$. Under bootstrap-tail sensitivity, two contrasts survive BH18/Holm18 (Gemini MiroFish vs.\ generic $q=.0007$ and vs.\ mismatch $q=.0108$; Gemini Trading vs.\ generic/mismatch $q=.0587$).

On absolute scales, MiroFish is a pairwise preference outcome with no single-arm absolute plausibility score. In Trading (60 paired cases, equal weighting over 34 tickers), Gemini's matched MAE drops from $.08757$ (generic) to $.08150$ (RAIL), a $6.93\%$ relative error reduction, and from $.08678$ (mismatch, $6.08\%$ relative reduction); GPT's RAIL MAE is $.08095$ vs.\ $.08039$ (generic), $.08167$ (mismatch), and $.08061$ (off-stage). In ChatDev, Gemini passes $24/50$ ($48\%$) vs.\ $25/50$ ($50\%$ generic), $24/50$ ($48\%$ mismatch), and $21/50$ ($42\%$ off-stage; $+.060$, $[.000,.140]$ touches zero, sign-flip $q=.5711$); GPT passes $25/49$ ($51.0\%$) vs.\ $24/49$ ($49.0\%$) on generic/mismatch (task 239 omitted) and $26/50$ ($52.0\%$) vs.\ $26/50$ on off-stage.

\subsection{Exploratory Historical Archive: Final-Role Priority Replay}
\label{app:priority_replay}
For completeness and transparency, we also record a separate exploratory final-decision-role replay (\codepath{tau_priority_replay_v1}) executed under an independent protocol and not pooled with E05 or cited as a main-text validation claim. Comparing high-priority (\texttt{HIGH}) against low-priority (\texttt{LOW}) or no-guidance (\texttt{NONE}) cards at the final trading role yields null MAE differences across both backbones (all four Holm-adjusted $p=1.000$): for GPT-5.4-mini, \texttt{HIGH} vs.\ \texttt{LOW} ($n=59$, 33 tickers) gives $-.00046$ ($[-.00148,.00063]$, $p=.421$) and \texttt{HIGH} vs.\ \texttt{NONE} ($n=56$, 34 tickers) gives $+.00004$ ($[-.00057,.00069]$, $p=.902$); for Gemini-3.1-Flash-Lite, \texttt{HIGH} vs.\ \texttt{LOW} ($n=55$, 31 tickers) gives $+.00003$ ($[-.00145,.00151]$, $p=.967$) and \texttt{HIGH} vs.\ \texttt{NONE} ($n=57$, 32 tickers) gives $-.00025$ ($[-.00132,.00069]$, $p=.648$). Consistent with our main-text interpretation, $|\tau - \tau^\star|$ serves as an application-specific prioritization heuristic rather than a predictor of guaranteed downstream gains.

\end{document}